\documentclass[11pt,draftcls,onecolumn,journal]{IEEEtran}
\usepackage{graphics}
\usepackage{amssymb}
\usepackage{graphicx}
\usepackage{fancybox}
\usepackage{amsmath}
\usepackage{subfigure}
\usepackage{bbm}
\usepackage{color}
\usepackage{algorithm}
\usepackage{algorithmic}
\usepackage{hyperref}

\usepackage{tikz}
\usepackage{amsmath, amssymb}
\usepackage{xcolor}
\usetikzlibrary{arrows.meta, decorations.pathreplacing}
\usepackage{pgfplots}   % used by the data-driven figures of Section~VI (text_file/figures/)
\pgfplotsset{compat=1.16}

\definecolor{likcol}{RGB}{30, 100, 180}
\definecolor{qcol}{RGB}{190, 80, 20}
\definecolor{qcol2}{RGB}{180, 120, 60}   % lighter colour for Q at theta_{t+1}
\definecolor{thetacol}{RGB}{50, 150, 70}
\definecolor{axiscol}{RGB}{60, 60, 60}

\definecolor{obsblue}{RGB}{52, 120, 190}
\definecolor{hidgold}{RGB}{210, 150, 30}
\definecolor{paramgreen}{RGB}{50, 160, 80}
\definecolor{arrowgray}{RGB}{100, 100, 110}
\definecolor{bglight}{RGB}{245, 248, 252}
\definecolor{bggold}{RGB}{255, 250, 230}
\definecolor{datacol}{RGB}{40, 100, 180}
\definecolor{modelcol}{RGB}{50, 150, 70}
\definecolor{codecol}{RGB}{180, 80, 20}
\definecolor{bgdata}{RGB}{235, 243, 255}
\definecolor{bgmodel}{RGB}{235, 250, 238}
\definecolor{bgcode}{RGB}{255, 243, 232}
\definecolor{bgbits}{RGB}{245, 245, 215}

\newcommand{\eg}{\emph{e.g.}}
\newcommand{\ie}{\emph{i.e.}}

\newcommand{\E}{\mathbb{E}}
\newcommand{\KL}{\text{KL}}

\DeclareMathOperator*{\argmax}{arg max}

\newtheorem{thm}{Theorem}
\newtheorem{cor}{Corollary}
\newtheorem{lem}{Lemma}

\begin{document}
\title{A coding interpretation of the EM algorithm}
\author{Cristian R. Rojas and Olga Varlakova
\thanks{This work has been submitted to the IEEE for possible publication.
Copyright may be transferred without notice, after which this version may
no longer be accessible.}}
\maketitle

The expectation-maximization (EM) algorithm can be understood as a search for the shortest description of the observed data. Starting from this idea, we derive EM and explain the origin of its \(Q\)-function, the monotone increase of the likelihood, and its convergence behavior. The same perspective leads naturally to variational Bayes. Two worked examples, one of which can be followed by hand, illustrate the main ideas.

%====================================

\section{Scope} \label{sec:scope}

The EM algorithm~\cite{Dempster-Laird-Rubin-77} is a standard tool for maximum likelihood (ML) estimation when part of the data is missing, or when the model involves \emph{latent} variables that cannot be measured. EM iteratively maximizes a surrogate of the log-likelihood, traditionally called the $Q$-function. Introductions to EM, including earlier articles in this magazine~\cite{Moon-96,Stoica-Selen-04}, typically state $Q$ and then prove that it minorizes the log-likelihood, presenting EM as a minorization--maximization method. However, many alternative minorizers could be employed, and these derivations do not explain why EM uses this particular one.

In this lecture note, we derive EM, including its specific $Q$-function, from a single principle: describe the observed data with as few bits as possible. We combine three known ideas: the \emph{fake-data} derivation of EM~\cite{Efron-Hastie-16}, Rissanen's \emph{minimum description length} (MDL) view of ML~\cite{Rissanen-78}, and \emph{bits-back coding}~\cite{Hinton-vanCamp-93,Frey-Hinton-97}. The result is a short identity, \eqref{eq:bits_back_KL}, from which most properties of EM follow, such as the form of $Q$, the monotone increase of the likelihood, the lower bound, the speed of convergence, and extensions to variational Bayes.

The free-energy view of EM is due to Neal and Hinton~\cite{Neal-Hinton-98}, an information-theoretic view of variational learning based on bits-back coding was given by Honkela and Valpola~\cite{Honkela-Valpola-04}, and MacKay's textbook discusses both~\cite[Sec.~28.3 and Ch.~33]{MacKay-03}. However, these ideas are spread over the literature, and are rarely connected to the way EM is taught in signal processing.

Our aim is a self-contained derivation for signal processing readers. Beyond collecting these ideas, this note adds three elements: \emph{i)} the observation \eqref{eq:Q_codelength} that $-Q/\ln 2$ is the code length of the fake completed data, so that the M-step is the MDL principle applied to the completed data, which links the fake-data and the coding views of EM; \emph{ii)} a coding interpretation of the classical missing-information identity \eqref{eq:missing_info}, which relates the width of the lower bound to the speed of convergence of EM; and \emph{iii)} two worked examples, one of which can be followed by hand.

%====================================

\section{Relevance} \label{sec:relevance}

EM is among the most widely used estimation methods in signal processing, communications, system identification, and machine learning: it is used, \eg, in the estimation of Gaussian mixtures and hidden Markov models, in blind channel estimation, and in the identification of state-space models with the help of Kalman smoothing. Yet it is often applied as a recipe, whose particular $Q$-function remains mysterious. The coding perspective developed here explains this choice, gives intuition about when EM converges slowly, and leads naturally to variational inference methods, which are now widely used in signal processing and machine learning.

%====================================

\section{Prerequisites} \label{sec:prereq}

This lecture note requires basic knowledge of probability and statistics, in particular of maximum likelihood estimation. Some familiarity with information theory is helpful, but not required: the necessary results are summarized in Sidebar~\ref{sidebar-SIT}.

%====================================

\section{Problem Statement} \label{sec:problem}

Let $x_1, \dots, x_n$ be independent samples from a probability mass function (pmf) $p(x; \theta^\ast)$, which belongs to a family $\{p(x; \theta)\}$ parameterized by $\theta$, and where the true parameter value $\theta^\ast$ is unknown. Suppose that each sample is the observed part of a pair $(x_i, z_i)$, whose second component, the \emph{latent variable} $z_i$, is not measured, so that
\begin{equation} \label{eq:marginal}
p(x; \theta) = \sum_z p(x, z; \theta).
\end{equation}
The maximum likelihood (ML) estimate of $\theta$ maximizes the log-likelihood $\ell(\theta) := \sum_{i=1}^n \ln p(x_i; \theta)$. In many problems of interest, such as mixture models, hidden Markov models, and censored or missing data, the \emph{complete-data} pmf $p(x, z; \theta)$ is simple, and its ML estimate is often available in closed form, whereas the sum in \eqref{eq:marginal} makes $\ell$ hard to evaluate and to maximize. The EM algorithm~\cite{Dempster-Laird-Rubin-77} circumvents this difficulty by iterating, from an initial estimate $\theta_0$,
\begin{align} \label{eq:EM}
\theta_{t+1} = \argmax_\theta Q(\theta; \theta_t),
\end{align}
where
\begin{align*}
  Q(\theta; \theta_t) := \sum_{i=1}^n \E_{z \sim p(z | x_i; \theta_t)}\{\ln p(x_i, z; \theta)\},
\end{align*}
\ie, by alternating the computation of an expectation (E-step) with a complete-data maximization (M-step).

The recipe \eqref{eq:EM} is easy to state and to implement, but neither the particular form of $Q$ nor the reason why maximizing it should help is evident: many other surrogates of $\ell$ could be devised. In this lecture note, we address the following questions:
\begin{enumerate}
\item Where does the $Q$-function come from? Can \eqref{eq:EM} be derived from first principles, and interpreted in terms of data compression, as ML itself can be?
\item What is the relation between the fixed points of \eqref{eq:EM} and the ML estimate?
\item How is $Q(\cdot\,; \theta_t)$ related to $\ell$, and does each iteration of \eqref{eq:EM} increase $\ell$?
\item How does the same reasoning extend to models in which the E-step is intractable, and to Bayesian estimation, in which $\theta$ is itself random?
\end{enumerate}
Question~1 is answered in Sections~\ref{subsec:MDL}--\ref{subsec:coding}, Question~2 in Section~\ref{subsec:self-consistency}, Question~3 in Sections~\ref{subsec:coding} and~\ref{subsec:lower_bound}, and Question~4 in Section~\ref{subsec:var_Bayes}.

To keep the presentation simple, we assume that all random variables are discrete. For continuous variables, pmfs are replaced by densities and sums by integrals (see Sidebar~\ref{sidebar-SIT}), as in the second example of Section~\ref{sec:example}.

%====================================

\section{Solution} \label{sec:solution}

%---------------------------------------------------------------

\subsection{Minimum description length principle}\label{subsec:MDL}

To connect ML with coding, we measure information in bits, \ie, we replace $\ln$ by $\log_2$; this only scales $\ell$ by $1/\ln 2$, and does not change the ML estimate $\hat\theta$. By the source coding theorem (Sidebar~\ref{sidebar-SIT}), a code designed for the pmf $p(x;\theta)$ ideally spends $-\log_2 p(x;\theta)$ bits on the symbol $x$, so describing the observed samples with this code takes
\begin{equation} \label{eq:MDL}
-\sum_{i=1}^n \log_2 p(x_i; \theta) = -\frac{\ell(\theta)}{\ln 2} \ \text{bits}.
\end{equation}
Therefore, the ML estimate selects, among the ``codes'' $p(\cdot\,;\theta)$, the one that describes the observed data with the fewest bits. This is the coding interpretation of ML that underlies J.~Rissanen's MDL principle~\cite{Rissanen-78}.
%It holds for every $n$.
Moreover, on average, using a code for $p(\cdot\,;\theta)$ instead of $p(\cdot\,;\theta^*)$ spends $H + \KL(p(\cdot\,;\theta^\ast) \| p(\cdot\,;\theta))$ bits per sample, where $H$ is the entropy of the source (Corollary~\ref{cor:mismatch} in Sidebar~\ref{sidebar-SIT}); this is minimized at $\theta = \theta^\ast$, so ML can be seen as a search for the code that is matched to the true source.

%---------------------------------------------------------------

\subsection{EM through fake data} \label{subsec:sampling}

\begin{figure}
\begin{center}
\begin{tikzpicture}[scale=0.8, transform shape,
  obs/.style={circle, draw=obsblue, fill=obsblue!15, line width=1.4pt,
              minimum size=0.85cm, inner sep=1pt, font=\small\bfseries},
  samp/.style={circle, draw=hidgold!80!black, fill=hidgold!15, line width=1.2pt,
               minimum size=0.75cm, inner sep=1pt, font=\small\bfseries},
  param/.style={rectangle, rounded corners=4pt, draw=paramgreen!80!black,
                fill=paramgreen!15, line width=1.4pt,
                minimum width=1.2cm, minimum height=0.85cm, font=\small\bfseries},
  arr/.style={-{Stealth[length=6pt]}, line width=1.3pt, color=arrowgray},
  darr/.style={-{Stealth[length=5pt]}, line width=1.1pt, color=hidgold!70!black, dashed},
  boxlabel/.style={font=\bfseries\small},
]
%% outer box (complete data) and inner box (incomplete data)
\draw[hidgold!70!black, rounded corners=8pt, fill=bggold, line width=1.3pt, dashed]
  (2.6, -3.95) rectangle (9.5, 1.25);
\node[boxlabel, color=hidgold!80!black, anchor=south east] at (9.5, 1.25) {Complete data};
\draw[obsblue!60, rounded corners=6pt, fill=bglight, line width=1.2pt]
  (2.9, -3.65) rectangle (4.1, 0.55);
\node[boxlabel, color=obsblue, anchor=south west] at (2.6, 1.25) {Incomplete data};
%% theta
\node[param] (theta) at (0.3, -1.55) {$\theta$};
\draw[arr, paramgreen!80!black] (theta.east) -- (2.9, -1.55);
\node[above, font=\small, color=paramgreen!70!black] at (1.85, -1.5) {$p(x;\theta)$};
%% one row per observed sample: x_i and its fake samples z_i^1, ..., z_i^m
\foreach \i/\y in {1/0, 2/-1.2, n/-3.1} {
  \node[obs] (x\i) at (3.5, \y) {$x_\i$};
  \draw[hidgold!50, rounded corners=5pt, line width=0.8pt] (5.2, \y-0.48) rectangle (9.25, \y+0.48);
  \node[samp] at (5.75, \y) {$z_\i^1$};
  \node[samp] at (6.85, \y) {$z_\i^2$};
  \node at (7.75, \y) {$\cdots$};
  \node[samp] at (8.7, \y) {$z_\i^m$};
  \draw[darr] (x\i.east) -- (5.2, \y);
}
\node[font=\normalsize, color=obsblue!50] at (3.5, -2.05) {$\vdots$};
\node[font=\normalsize, color=hidgold!70!black] at (7.2, -2.05) {$\vdots$};
\end{tikzpicture}
\end{center}
\caption{Generation of fake data: each observed sample $x_i$ is completed with $m$ samples $z_i^1, \dots, z_i^m$ of the latent variable, drawn from $p(z|x_i;\theta_t)$.}
\label{fig:fake_data}
\end{figure}
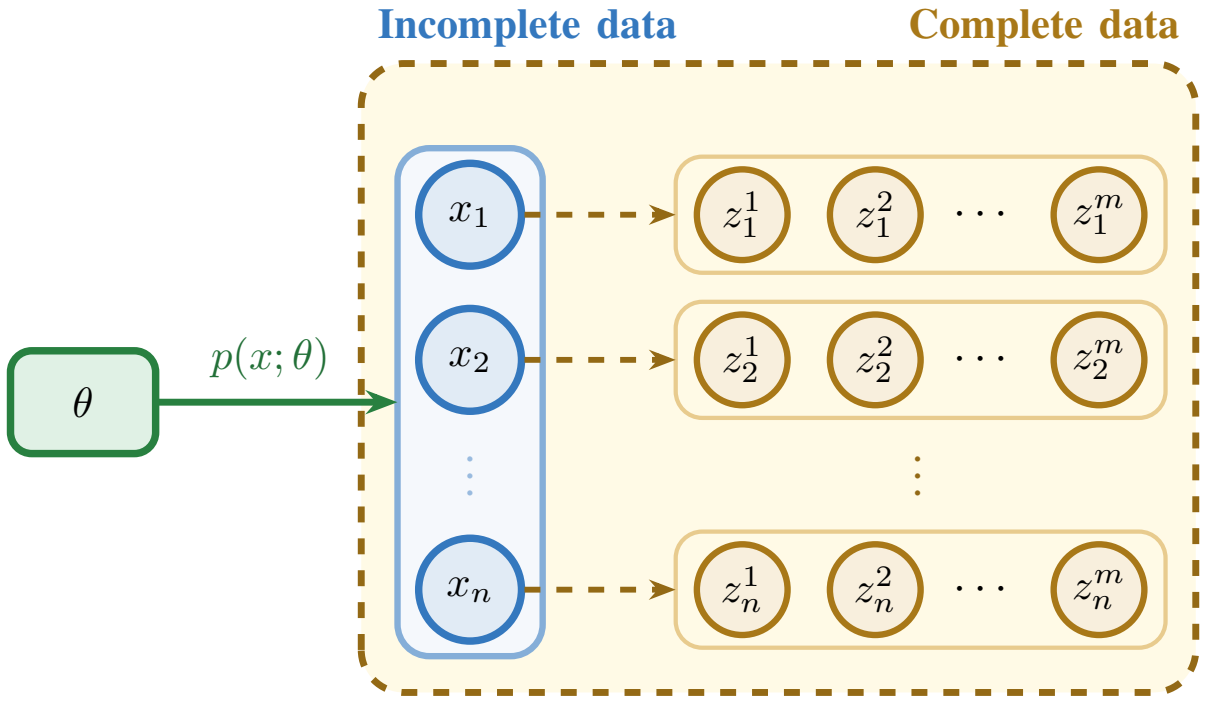

There are situations where computing $p(x; \theta)$ is difficult, while $p(x, z; \theta)$ is easier to work with, where $z$ corresponds to a hidden or unobserved variable. A typical example is that of hidden Markov models, where the state of the Markov chain is a latent variable. To use $p(x, z; \theta)$, assume that $p(z | x; \theta)$ is available, so that for a fixed estimate $\theta_t$ and each $x_i$ we can generate, by sampling, many independent samples of $z$, say, $z_i^1$, \dots, $z_i^m$, with distribution $p(z | x_i; \theta_t)$. Let $d_i(z')$ be the number of samples $z_i^j$ equal to $z'$; note that $\sum_{z'} d_i(z') = m$, and that for large $m$ we have that $d_i(z') / m \approx p(z' | x_i; \theta_t)$ by the law of large numbers. Figure~\ref{fig:fake_data} depicts the generation of the samples $z_i^j$.

\emph{Example: Censored lifetimes.}  Consider a medical study involving six subjects, with observed follow-up times
%Consider six subjects in a medical study, whose lifetimes are
\[
2,\quad 3^+,\quad 5,\quad 6^+,\quad 8,\quad 9,
\]
where ``$+$'' indicates that the subject left the study at the indicated time, so that we only know that the subject survived beyond that time. We return to this example in Section~\ref{subsec:KM}.
%where ``$+$'' marks a subject that left the study at that time, so that its lifetime is only known to exceed it (this example is completed in Section~\ref{subsec:KM}).
Here, the lifetimes of the subjects $3^+$ and $6^+$ are the latent variables. Let $\theta$ be the pmf of the lifetime on the observed event times $2, 5, 8, 9$, and let the current estimate $\theta_0$ be uniform. Then, the observation $3^+$ can be completed with the possible lifetimes $5$, $8$ and $9$, initially with probability $\tfrac13$ each, and $6^+$ with $8$ and $9$, with probability $\tfrac12$ each. With $m = 6$ fake copies, $3^+$ could, \eg, be completed as $5, 9, 8, 8, 5, 9$, and $6^+$ as $9, 8, 8, 9, 9, 8$. Each fake copy is a complete data set of six lifetimes, from which a pmf is easy to estimate: its ML estimate is just the relative frequency of each lifetime.

Then, we can use ML on all the fake copies to obtain a better estimate of $\theta$ as
\begin{align} \label{eq:Q_function}
\theta_{t+1}
&= \argmax_{\theta} \prod_{i=1}^n \prod_{j=1}^m p(x_i, z_i^j ; \theta) \nonumber \\
&= \argmax_{\theta} \sum_{i=1}^n \sum_{j=1}^m \ln p(x_i, z_i^j ; \theta) \nonumber \\
&= \argmax_{\theta} \sum_{i=1}^n \sum_{z'} \frac{d_i(z')}{m} \ln p(x_i, z' ; \theta) \nonumber \\
&\approx \argmax_{\theta} \sum_{i=1}^n \sum_{z'} p(z' | x_i; \theta_t) \ln p(x_i, z' ; \theta) \nonumber \\
&= \argmax_{\theta} \sum_{i=1}^n \E_{z \sim p(z|x_i; \theta_t)}\{\ln p(x_i, z ; \theta)\}.
\end{align}
This iteration on $t$ is the so-called \emph{expectation-maximization (EM) algorithm}, and the function being maximized in the last step is the so-called $Q$-function. This derivation of EM is described, \eg, in \cite[Sec.~9.5]{Efron-Hastie-16} as the \emph{fake-data principle}. The approximation in the fourth line becomes exact in the limit $m \to \infty$, under standard regularity conditions (\eg, a unique maximizer and uniform convergence of the objective in $\theta$). We use this argument only as a motivation: the properties of EM derived below do not rely on it. In the example, as $m \to \infty$, the subject $3^+$ contributes a weight of $\tfrac13$ to each of the lifetimes $5$, $8$ and $9$, and $6^+$ a weight of $\tfrac12$ to $8$ and $9$; the relative frequencies of the completed data then give the next estimate $\theta_1 = (\tfrac16, \tfrac29, \tfrac{11}{36}, \tfrac{11}{36})$ for the lifetimes $(2, 5, 8, 9)$, as computed in Section~\ref{subsec:KM}, where $\theta_t$ is denoted $p^t$.

Note that since the expectation is with respect to a conditional probability evaluated at the current estimate $\theta_t$, not at the maximizing argument $\theta$, the EM method is not directly maximizing $\sum_i \ln p(x_i; \theta)$, as in ML. 
However, up to an additive constant independent of $\theta$, the $Q$-function is a lower bound on the log-likelihood $\ell$, as we will see in Section~\ref{subsec:lower_bound}.
%However, the $Q$-function is actually a lower bound of the original log-likelihood function $\ell$, as we will see in Section~\ref{subsec:lower_bound}.

\subsection{A coding interpretation of EM} \label{subsec:coding}

The fake-data principle of Section~\ref{subsec:sampling} explains where the $Q$-function comes from, but not why the estimate that best explains the fake data should also improve the fit to the real data $x_1, \dots, x_n$, which is what the MDL principle of Section~\ref{subsec:MDL} asks for. To answer this question, we now construct an actual code for $x_1, \dots, x_n$ that goes through the latent variables.

Suppose that Alice wants to send $x_1, \dots, x_n$ to Bob, and that both know the model $p(x, z; \theta)$ and the parameter values involved. The ideal code would spend $-\log_2 p(x_i; \theta)$ bits on $x_i$, but it requires $p(x_i;\theta) = \sum_z p(x_i, z; \theta)$, which is precisely what is hard to compute. On the other hand, codes for $p(z;\theta)$ and $p(x | z; \theta)$ might be easy to construct; \eg, in a Gaussian mixture, $z$ is the label of the mixture component, and $p(x|z;\theta)$ is a Gaussian. This suggests the following scheme: for each $x_i$, Alice chooses a value $z_i$ at random, according to a pmf $q_i$ which may depend on $x_i$, and sends $z_i$ using a code for $p(z;\theta)$, followed by $x_i$ using a code for $p(x|z_i;\theta)$. Bob first decodes $z_i$, and then, knowing $z_i$, decodes $x_i$. This message takes $-\log_2 p(z_i;\theta) - \log_2 p(x_i|z_i;\theta) = -\log_2 p(x_i, z_i; \theta)$ bits, so its average length, over Alice's random choice of $z_i$, is
\begin{equation} \label{eq:complete_length}
\E_{Z \sim q_i}\{-\log_2 p(x_i, Z; \theta)\}.
\end{equation}
When $q_i = p(\cdot\,| x_i; \theta_t)$, summing \eqref{eq:complete_length} over $i$ gives the central observation of this note:
\begin{align} \label{eq:Q_codelength}
-\frac{Q(\theta;\theta_t)}{\ln 2}
= \sum_{i=1}^n \E_{Z \sim p(\cdot | x_i; \theta_t)}\{-\log_2 p(x_i, Z; \theta)\}
\approx \frac1m \sum_{i=1}^n \sum_{j=1}^m \bigl[-\log_2 p(x_i, z_i^j; \theta)\bigr],
\end{align}
\ie, $-Q/\ln 2$ is the number of bits, per fake copy, needed to describe the completed data set $\{(x_i, z_i^j)\}$ with a code for $\theta$. Comparing this with \eqref{eq:Q_function}, we can see that \emph{the M-step of EM is the MDL principle applied to the completed data}: it picks the value of $\theta$ whose code compresses the completed data the most.

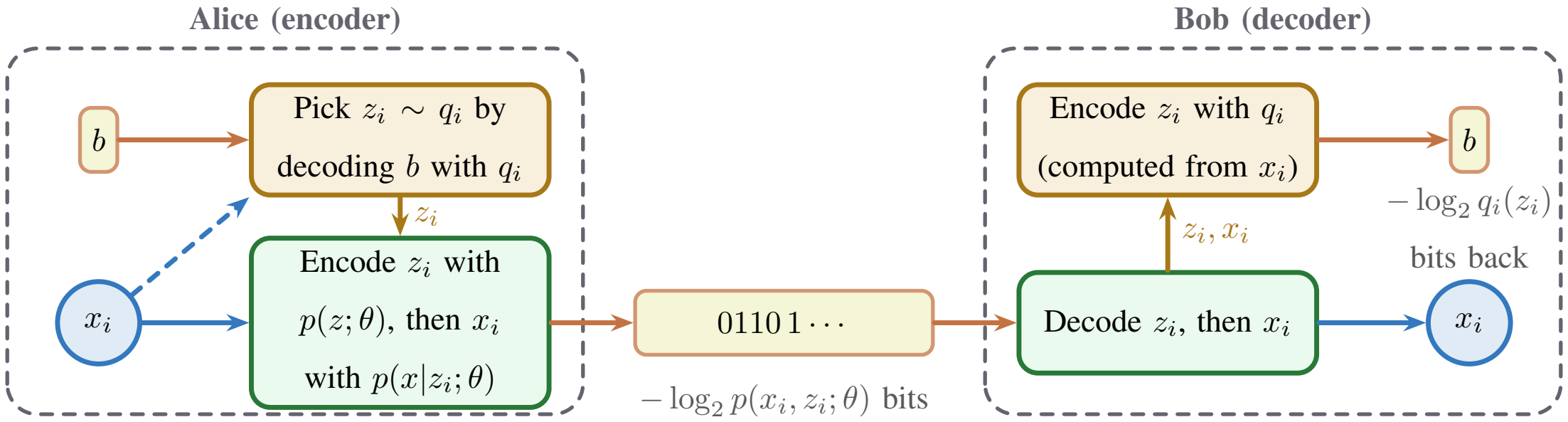
\begin{figure*}[t]
\begin{center}
\begin{tikzpicture}[scale=0.85, transform shape,
  >=Stealth, line cap=round, line join=round,
  arr/.style={-{Stealth[length=6pt]}, line width=1.3pt},
  blk/.style={rectangle, rounded corners=5pt, line width=1.3pt,
              minimum height=1.1cm, text width=3.0cm, align=center, font=\small},
  obs/.style={circle, draw=obsblue, fill=obsblue!15, line width=1.3pt,
              minimum size=0.9cm, font=\small\bfseries},
  bits/.style={rectangle, rounded corners=3pt, draw=codecol!60, fill=bgbits,
               line width=1.0pt, font=\small, minimum height=0.7cm, align=center},
]

%% Frames for the two parties
\draw[arrowgray, dashed, rounded corners=8pt, line width=1pt] (-1.4,-1.0) rectangle (4.9,3.0);
\node[font=\bfseries\small, color=arrowgray] at (1.75,3.3) {Alice (encoder)};
\draw[arrowgray, dashed, rounded corners=8pt, line width=1pt] (9.3,-1.0) rectangle (15.6,3.0);
\node[font=\bfseries\small, color=arrowgray] at (12.45,3.3) {Bob (decoder)};

%% Alice
\node[obs] (x) at (-0.4,0) {$x_i$};
\node[bits] (b) at (-0.4,2) {$b$};
\node[blk, draw=hidgold!80!black, fill=hidgold!15] (S) at (2.9,2)
  {Pick $z_i \sim q_i$ by decoding $b$ with $q_i$};
\node[blk, draw=modelcol!80!black, fill=bgmodel] (E) at (2.9,0)
  {Encode $z_i$ with $p(z;\theta)$, then $x_i$ with $p(x|z_i;\theta)$};
\draw[arr, codecol!80] (b) -- (S);
\draw[arr, obsblue, dashed] (x) -- (S.south west);
\draw[arr, obsblue] (x) -- (E);
\draw[arr, hidgold!80!black] (S) -- node[right, font=\small] {$z_i$} (E);

%% Channel
\node[bits, text width=3.0cm] (C) at (7.1,0) {$0110\,1\cdots$};
\node[font=\small, color=black!65] at (7.1,-0.85) {$-\log_2 p(x_i,z_i;\theta)$ bits};
\draw[arr, codecol!80] (E) -- (C);

%% Bob
\node[blk, draw=modelcol!80!black, fill=bgmodel] (D) at (11.3,0)
  {Decode $z_i$, then $x_i$};
\node[obs] (xo) at (14.6,0) {$x_i$};
\node[blk, draw=hidgold!80!black, fill=hidgold!15] (R) at (11.3,2)
  {Encode $z_i$ with $q_i$ (computed from $x_i$)};
\node[bits] (bo) at (14.6,2) {$b$};
\node[font=\small, color=black!65, align=center] at (14.6,1.05)
  {$-\log_2 q_i(z_i)$\\ bits back};
\draw[arr, codecol!80] (C) -- (D);
\draw[arr, obsblue] (D) -- (xo);
\draw[arr, hidgold!80!black] (D) -- node[right, font=\small] {$z_i, x_i$} (R);
\draw[arr, codecol!80] (R) -- (bo);
\end{tikzpicture}
\end{center}
\caption{Bits-back coding of $x_i$ through a latent variable. Alice uses bits of a secondary message $b$ to pick $z_i$ at random from $q_i$, and sends $(z_i, x_i)$ with a code for the complete-data model, at a cost of about $-\log_2 p(x_i, z_i; \theta)$ bits. Bob decodes $(z_i, x_i)$, computes $q_i$, and recovers the approximately $-\log_2 q_i(z_i)$ bits of $b$ that Alice used. The net cost of $x_i$ is $-\log_2 p(x_i, z_i; \theta) + \log_2 q_i(z_i)$ bits.}
\label{fig:bits_back}
\end{figure*}

\emph{Getting the bits back.} The suggested scheme is wasteful: Bob only wants $x_i$, but he also receives $z_i$, a value that Alice made up. Indeed, by the chain rule $p(x_i,z;\theta) = p(x_i;\theta)\,p(z|x_i;\theta)$, \eqref{eq:complete_length} equals $-\log_2 p(x_i;\theta) + \E_{Z\sim q_i}\{-\log_2 p(Z|x_i;\theta)\}$, \ie, the length of the ideal code for $x_i$, plus the cost of describing a latent value that Bob does not need. 
%Surprisingly, most of this extra cost can be recovered, by an argument known as 
Surprisingly, some or even all of this extra cost can be recovered through a technique known as \emph{bits-back coding}~\cite{Hinton-vanCamp-93,Frey-Hinton-97}; see Figure~\ref{fig:bits_back}. Suppose that Alice also has a secondary message $b$ to send to Bob, whose bits look like independent fair coin flips (\eg, because $b$ is itself the output of a good compressor; see Lemma~\ref{lem:fair_bits} in Sidebar~\ref{sidebar-SIT}). Instead of using a random number generator to pick $z_i \sim q_i$, Alice feeds the bits of $b$ into a \emph{decoder} for a code designed for $q_i$. By Lemma~\ref{lem:fair_bits}, this produces a $z_i$ distributed according to $q_i$, and it consumes $-\log_2 q_i(z_i)$ bits of $b$. Bob, after decoding $z_i$ and $x_i$, can compute $q_i$ himself (in EM, $q_i = p(\cdot\,|x_i;\theta_t)$ depends only on $x_i$ and $\theta_t$), and \emph{encode} $z_i$ with the code for $q_i$, thus recovering the bits of $b$ that Alice used. Those bits were therefore not wasted on $z_i$: they carried part of the secondary message.

For instance, consider again the censored lifetimes of Section~\ref{subsec:sampling}. Under $q_i=p(\cdot|x_i;\theta_0)$, the latent lifetime of subject $6^+$ has two equally likely values, $8$ and $9$.
%For instance, in the Kaplan--Meier example of Section~\ref{subsec:sampling}, the latent lifetime of the censored subject $6^+$ has two equally likely values, $8$ and $9$, under $q_i = p(\cdot\,|x_i;\theta_0)$.
Alice reads the next bit of the secondary message $b$, and chooses $z_i = 8$ if that bit is $0$, and $z_i = 9$ if it is $1$. Once Bob has decoded $z_i$ (and $x_i$, from which he computes $q_i$), he knows which lifetime was chosen, and therefore also knows that bit of $b$. Consequently, one bit of the transmission has served two purposes: it described $z_i$, and it delivered one bit of the secondary message. In general, choosing $z_i$ consumes, and Bob gives back, $-\log_2 q_i(z_i)$ bits: here, $-\log_2 \tfrac12 = 1$ bit for $6^+$, and $\log_2 3 \approx 1.58$ bits for $3^+$, whose three possible lifetimes are equally likely under $\theta_0$; since this pmf is not dyadic, the latter figure holds asymptotically, with block coding (Sidebar~\ref{sidebar-SIT}). In total, $\log_2 6 \approx 2.58$ bits are given back, a number that we will meet again in Section~\ref{subsec:KM}.

The net number of bits spent on $x_i$ is thus $-\log_2 p(x_i,z_i;\theta) + \log_2 q_i(z_i)$, whose average is
\begin{align}
L_i(q_i, \theta)
&:= \E_{Z \sim q_i}\{-\log_2 p(x_i, Z; \theta)\} - H(q_i) \label{eq:bits_back_length} \\
&\phantom{:}= -\log_2 p(x_i;\theta) + \KL\bigl(q_i \,\|\, p(\cdot\,|x_i;\theta)\bigr), \label{eq:bits_back_KL}
\end{align}
where $H(q_i) := -\E_{Z\sim q_i}\{\log_2 q_i(Z)\}$, and \eqref{eq:bits_back_KL} follows from the chain rule. Equation~\eqref{eq:bits_back_KL} is the key to the coding interpretation of EM: \emph{the bits-back code for $x_i$ is longer than the ideal (but unavailable) code for $x_i$ by exactly the Kullback--Leibler divergence between the pmf $q_i$ that Alice uses to select the latent variable and the posterior pmf of the latent variable under the coding model}. Since $\KL \geq 0$ (Lemma~\ref{lem:Gibbs} in Sidebar~\ref{sidebar-SIT}), the bits-back code can never beat the ideal code, but it matches it if, and only if, $q_i = p(\cdot\,|x_i;\theta)$.

\emph{EM as an alternating minimization of description length.} Let $q := (q_1, \dots, q_n)$, and let $F(q, \theta) := \sum_{i=1}^n L_i(q_i, \theta)$ be the total net length of the bits-back code. Both steps of EM minimize $F$, one argument at a time:
\begin{itemize}
\item \emph{E-step:} For $\theta = \theta_t$ fixed, by \eqref{eq:bits_back_KL}, $F(\cdot, \theta_t)$ is minimized by $q^t_i := p(\cdot\,|x_i;\theta_t)$, at which $F(q^t,\theta_t) = -\ell(\theta_t)/\ln 2$: Alice should select the latent variables according to their posterior distribution, so that the bits-back code is as good as the ideal code for $\theta_t$.
\item \emph{M-step:} For $q = q^t$ fixed, the entropies $H(q^t_i)$ in \eqref{eq:bits_back_length} do not depend on $\theta$, so minimizing $F(q^t, \cdot)$ amounts to minimizing \eqref{eq:Q_codelength}, \ie, to maximizing $Q(\theta;\theta_t)$. The bits given back do not affect the choice of the code.
\end{itemize}
Hence, EM is a coordinate descent method on $F$; this view is due to Neal and Hinton~\cite{Neal-Hinton-98}, who called $F$ (measured in nats) the \emph{free energy}. A direct consequence is that EM never increases the description length of the observed data: by \eqref{eq:bits_back_KL} and the two steps,
\begin{equation} \label{eq:monotone}
-\frac{\ell(\theta_{t+1})}{\ln 2} \leq F(q^t, \theta_{t+1}) \leq F(q^t, \theta_t) = -\frac{\ell(\theta_t)}{\ln 2},
\end{equation}
so $\ell(\theta_{t+1}) \geq \ell(\theta_t)$. The M-step need not be solved exactly: any $\theta_{t+1}$ with $Q(\theta_{t+1};\theta_t) \geq Q(\theta_t;\theta_t)$ preserves \eqref{eq:monotone}, which justifies the \emph{generalized} EM algorithms~\cite{Dempster-Laird-Rubin-77}.
Similarly, the E-step may update only some of the $q_i$'s at a time, which leads to incremental versions of EM~\cite{Neal-Hinton-98}. In this case, $F$ remains nonincreasing, although the likelihood need not increase at every iteration.
%Similarly, the E-step may update only some of the $q_i$'s at a time, which leads to incremental versions of EM~\cite{Neal-Hinton-98}.

\emph{Three remarks on bits-back coding.}
First, Bob can compute $q_i$ because he knows $\theta_t$. For now, we assume that the parameter values are known to both Alice and Bob, and defer the cost of describing them to Section~\ref{subsec:var_Bayes}.
%First, Bob can compute $q_i$ only because he knows $\theta_t$; describing $\theta_t$ costs a number of bits that does not grow with $n$, and which we neglect until Section~\ref{subsec:var_Bayes}. 
Second, the code lengths above are idealized: they need not be integers, and they are exact only for dyadic pmfs, or asymptotically when long blocks of symbols are coded together (Sidebar~\ref{sidebar-SIT}). Third, Alice needs a secondary message to supply the random bits; in practice, the code of the previously transmitted samples can play this role, so that bits-back coding can be implemented with standard entropy coders~\cite{Frey-Hinton-97}.

%---------------------------------------------------------------

\subsection{Self-consistency} \label{subsec:self-consistency}

Every interior fixed point of EM is a stationary point of the log-likelihood. %EM is sound in the following sense: if $\theta_{t+1} = \theta_t =: \hat\theta$, then $\hat\theta$ is a stationary point of the log-likelihood. 
Indeed, assuming that $\theta_{t+1}$ lies in the interior of the parameter set and that all functions are differentiable, the gradient of $Q(\cdot\,;\theta_t)$ vanishes at its maximizer $\theta_{t+1} = \theta_t$. Using $\ln p(x_i, z; \theta) = \ln p(x_i; \theta) + \ln p(z|x_i; \theta)$, we obtain
\begin{align*}
0 &= \nabla_\theta Q(\theta; \theta_t)\big|_{\theta = \theta_t} \\
&= \nabla \ell(\theta_t) + \sum_{i=1}^n \sum_z p(z|x_i;\theta_t)\, \nabla_\theta \ln p(z|x_i;\theta)\big|_{\theta = \theta_t} \\
&= \nabla \ell(\theta_t) + \sum_{i=1}^n \nabla_\theta \Bigl[\sum_z p(z|x_i;\theta)\Bigr]_{\theta = \theta_t} = \nabla \ell(\theta_t),
\end{align*}
since $\sum_z p(z|x_i;\theta) = 1$ for all $\theta$. A stationary point need not be a maximum: Section~\ref{subsec:bpsk} shows a fixed point of EM that is a saddle point of $\ell$.
Conversely, every global ML estimate \(\hat\theta\) maximizes \(Q(\theta;\hat\theta)\) over \(\theta\) (and is therefore a fixed point of EM when the M-step has a unique solution), as follows from the lower bound in Section~\ref{subsec:lower_bound}. This property is known as \emph{self-consistency}, a term used by B. Efron~\cite{Efron-67}, who noted in his comment to~\cite{Dempster-Laird-Rubin-77} that the idea goes back to R.~A.~Fisher's work in 1925.
%The property that the ML estimate is a fixed point of EM is called \emph{self-consistency}, in the sense of B.~Efron~\cite{Efron-67}, who noticed in his comment to~\cite{Dempster-Laird-Rubin-77} that it goes back to R.~A.~Fisher (1925).
In coding terms, a fixed point of EM is a parameter value whose code cannot be improved using the fake data that it generates itself. Indeed, the completed data obtained by sampling the latent variables from $p(z|x_i;\hat\theta)$ are compressed best, on average, by the code designed for $\hat\theta$.
%In coding terms, a fixed point of EM is a parameter value whose code cannot be improved using the fake data that it generates itself: the completed data obtained by sampling the latent variables from $p(z|x_i;\hat\theta)$ are compressed best by the code designed for $\hat\theta$.

%---------------------------------------------------------------

\subsection{Lower bound and convergence rate} \label{subsec:lower_bound}

Adding the entropy of the posterior distribution of the latent variables to the $Q$-function gives a lower bound on the log-likelihood that is tight at the current estimate.
%It turns out that the $Q$-function is a lower bound of the log-likelihood function plus a constant (independent of $\theta$).
This follows directly from the coding interpretation of Section~\ref{subsec:coding}. Let $H_t := -\sum_{i=1}^n \sum_z p(z|x_i;\theta_t)\ln p(z|x_i;\theta_t)$ be the total entropy, in nats, of the posterior pmfs at iteration $t$, so that $H_t / \ln 2$ is the number of bits given back. Then $F(q^t,\theta) = -[Q(\theta;\theta_t) + H_t]/\ln 2$, and \eqref{eq:bits_back_KL} gives
\begin{align}
Q(\theta;\theta_t) + H_t
= \ell(\theta) - \ln 2 \sum_{i=1}^n \KL\bigl(q^t_i\,\|\,p(\cdot\,|x_i;\theta)\bigr)
\leq \ell(\theta) \label{eq:lower_bound}
\end{align}
for all $\theta$, with equality at $\theta = \theta_t$. Since $H_t$ does not depend on $\theta$, the $Q$-function is, up to a constant, a lower bound of the log-likelihood that touches it at $\theta_t$; Figure~\ref{fig:km_bound} in Section~\ref{subsec:KM} illustrates this for a concrete example. The coding explanation of this bound is simple: at iteration $t$, Alice selects the latent variables according to $\theta_t$, but encodes the data according to $\theta$. When $\theta \neq \theta_t$, these two choices are mismatched, and the code pays a penalty of $\KL(q^t_i\|p(\cdot\,|x_i;\theta))$ bits per sample with respect to the ideal code for $\theta$. The penalty vanishes at $\theta = \theta_t$. The M-step shortens this mismatched code; the ideal code for $\theta_{t+1}$ is no longer than the mismatched one, which in turn is no longer than the ideal code for $\theta_t$, and this is exactly the content of \eqref{eq:monotone}.

\emph{Curvature and speed of convergence.} Identity \eqref{eq:lower_bound} also explains when EM is slow.
Under the usual regularity conditions, the penalty term and its gradient vanish at $\theta=\theta_t$, and its Hessian there (in nats) is the Fisher information of the posterior distribution of the latent variables. %The penalty term and its gradient vanish at $\theta = \theta_t$, and its Hessian there (in nats) is the Fisher information of the posterior of the latent variables. 
Differentiating \eqref{eq:lower_bound} twice at $\theta = \theta_t$ thus gives
\begin{equation} \label{eq:missing_info}
-\nabla^2_\theta Q(\theta;\theta_t)\big|_{\theta=\theta_t} = -\nabla^2 \ell(\theta_t) + \mathcal{I}_m(\theta_t),
\end{equation}
where $\mathcal{I}_m(\theta_t) := \sum_{i=1}^n \E_{Z \sim q^t_i}\{-\nabla^2_\theta \ln p(Z|x_i;\theta)\}|_{\theta = \theta_t} \succeq 0$ is the \emph{missing information}: the information about $\theta$ that the latent variables would add if they were observed. 
Hence, at $\theta_t$, $Q$ is at least as sharply curved as $\ell$. When the latent variables carry much information that the observations do not reveal, the bound is narrow, and the M-step typically takes short steps. %Hence, $Q$ is more sharply curved than $\ell$, and the bound is narrow when the latent variables carry much information that the observations do not reveal; the M-step, which maximizes the bound, then takes short steps.

To quantify this, consider first a scalar parameter $\theta$, and let $i_o := -\ell''(\hat\theta) > 0$ and $i_m := \mathcal{I}_m(\hat\theta) \geq 0$ be the observed and the missing information at a maximum $\hat\theta$ of $\ell$. Near $\hat\theta$, $\ell(\theta) \approx \ell(\hat\theta) - \tfrac12 i_o (\theta - \hat\theta)^2$. For $\theta_t$ near $\hat\theta$, the penalty term $\ln 2 \sum_i \KL(q^t_i\,\|\,p(\cdot\,|x_i;\theta))$ in \eqref{eq:lower_bound} is approximately $\tfrac12 i_m (\theta - \theta_t)^2$, since its curvature at $\theta_t$ is $\mathcal{I}_m(\theta_t) \approx i_m$. The M-step maximizes the difference of these two parabolas, which gives
\begin{equation} \label{eq:scalar_rate}
\theta_{t+1} - \hat\theta \approx \lambda\,(\theta_t - \hat\theta), \qquad \lambda := \frac{i_m}{i_o + i_m} \in [0, 1).
\end{equation}
The factor $\lambda$ is the \emph{fraction of missing information}~\cite{Dempster-Laird-Rubin-77}: the share of the complete-data information $i_o + i_m$ that is lost because the latent variables are not observed. EM converges fast ($\lambda \approx 0$) when the latent variables add little to what the observations already say, and slowly ($\lambda \approx 1$) when they carry most of the information. For a vector $\theta$, the same argument suggests, and a first-order expansion of the EM map shows under the usual regularity conditions~\cite{Dempster-Laird-Rubin-77}, that
\begin{equation} \label{eq:vector_rate}
\theta_{t+1} - \hat\theta = (\mathcal{I}_o + \mathcal{I}_m)^{-1}\mathcal{I}_m\,(\theta_t - \hat\theta) + o(\|\theta_t - \hat\theta\|),
\end{equation}
with $\mathcal{I}_o := -\nabla^2 \ell(\hat\theta)$ and $\mathcal{I}_m := \mathcal{I}_m(\hat\theta)$. Thus, near $\hat\theta$, the EM error is approximately multiplied at each iteration by the matrix $(\mathcal{I}_o + \mathcal{I}_m)^{-1}\mathcal{I}_m$, whose largest eigenvalue generally determines the asymptotic rate of convergence (see Section~\ref{subsec:bpsk}).

%---------------------------------------------------------------

\subsection{Variational Bayes} \label{subsec:var_Bayes}

The coding interpretation extends naturally in two directions, which together lead to \emph{variational Bayes} (VB)~\cite{Honkela-Valpola-04,MacKay-03}.

First, identity \eqref{eq:bits_back_KL} holds for \emph{any} $q_i$: every way of selecting the latent variables gives a valid bits-back code, and the posterior is merely the best one. When the posterior is intractable, one can restrict each $q_i$ to a tractable family, \eg, of factorized pmfs, and minimize $F$ over that family. This is \emph{variational EM}~\cite{Neal-Hinton-98}: no step lengthens the code, and the divergence in \eqref{eq:bits_back_KL} becomes the number of bits wasted by not using the exact posterior.

Second, so far Bob was assumed to know $\theta$, whereas the MDL principle also charges for the description of $\theta$, which is what allows it to penalize complex models~\cite{Rissanen-78}. Bits-back coding handles this by treating $\theta$ as one more latent variable, shared by all samples, with the prior $p(\theta)$ as its code~\cite{Hinton-vanCamp-93}. If Alice selects $\theta$ and $z_{1:n} := (z_1, \dots, z_n)$ jointly from a distribution $q$, the argument that led to \eqref{eq:bits_back_KL} gives the net length
\begin{equation} \label{eq:VB_length}
F(q) = -\log_2 p(x_{1:n}) + \KL\bigl(q\,\|\,p(\theta, z_{1:n}\,|\,x_{1:n})\bigr),
\end{equation}
where $p(x_{1:n})$ is the \emph{marginal likelihood}, or \emph{evidence}, of the model; $-F(q)\ln 2$ is the \emph{evidence lower bound} (ELBO) of the machine learning literature. VB minimizes \eqref{eq:VB_length} over factorized distributions $q(\theta)\,q(z_{1:n})$, alternating between the two factors as EM alternates between its two steps.
To recover EM, let $q(\theta)$ be uniform on a small cell of fixed volume centered at $\theta'$. Its entropy is then independent of $\theta'$. In the limit of vanishing cell volume, the update of $q(z_{1:n})$ becomes the usual E-step, while updating the location of the cell amounts to maximizing $Q(\theta';\theta_t)+\ln p(\theta')$. This gives the maximum a posteriori version of EM, which reduces to EM itself for a flat prior~\cite{Dempster-Laird-Rubin-77}. 
%If $q(\theta)$ is restricted to be (approximately) a point mass, no bits are given back for $\theta$, and minimizing $F$ over its location maximizes $Q(\theta;\theta_t) + \ln p(\theta)$: this is the maximum a posteriori version of EM, which reduces to EM itself for a flat prior~\cite{Dempster-Laird-Rubin-77}.
Thus, EM can be viewed as a limiting case of VB in which the cost of describing $\theta$ is ignored. Accounting for this cost allows VB to compare models of different complexity through $F$, an upper bound on the description length $-\log_2 p(x_{1:n})$, in the spirit of the MDL principle. 
%Thus, EM is VB that ignores the cost of describing $\theta$, whereas VB charges each model for its parameters, so that $F$, an upper bound on the description length $-\log_2 p(x_{1:n})$, can be used (approximately) to compare models of different complexity, in agreement with the MDL principle.

%====================================

\section{Numerical Examples} \label{sec:example}

We illustrate the previous sections with two incomplete-data problems in which both steps of EM have a closed form. 
The first example revisits the censored lifetimes of Section~\ref{subsec:sampling} and shows how EM leads to the Kaplan-Meier estimator. It involves only discrete variables and is small enough to be worked out by hand.
%The first one, the Kaplan--Meier estimator, is small enough to be done by hand and uses discrete variables.
 The second one, blind estimation in a digital receiver, uses $100\,000$ samples: its latent variables are the transmitted bits, and its observations are continuous (so densities replace pmfs, see Sidebar~\ref{sidebar-SIT}). The Python code that reproduces all numbers and figures is available at \url{https://github.com/olgavarlakova/EM-coding-interpretation}.

%---------------------------------------------------------------

\subsection{Kaplan--Meier as EM for censored data} \label{subsec:KM}

In survival analysis, the lifetime $T_i$ of a subject is often \emph{right-censored}, \ie, the study ends, or the subject leaves it, at a time $y_i$ before the event occurs, so we only learn that $T_i > y_i$. The data are $x_i = (y_i, \delta_i)$, with $\delta_i = 1$ if $T_i = y_i$ was observed and $\delta_i = 0$ if the subject was censored. For censored subjects the lifetime $z_i = T_i$ is the latent variable; we assume independent, noninformative censoring and omit likelihood factors that do not depend on the lifetime distribution.

Let $\tau_1 < \dots < \tau_K$ be the distinct observed event times. We assume that the largest observation is an event, so that the nonparametric ML estimate assigns all its probability mass to these times. We can therefore parameterize the lifetime distribution by the pmf $\theta=p=(p_1,\ldots,p_K)$.
%, and let the parameter be the pmf $\theta = p = (p_1, \dots, p_K)$ of $T$ on these times (the largest observation is assumed to be an event, so that $p$ sums to one).
The log-likelihood of the observed data is
\[
\ell(p) = \sum_{i:\,\delta_i = 1} \ln p(y_i) + \sum_{i:\,\delta_i = 0} \ln \sum_{k:\,\tau_k > y_i} p_k,
\]
where the second sum marginalizes the latent lifetime. Its maximizer is the Kaplan--Meier (KM) estimator~\cite{Kaplan-Meier-58}.

\emph{E-step.} For a censored subject, $P(z_i = \tau_k | x_i; p^t) = w^t_{ik} := p^t_k / \sum_{j:\,\tau_j > y_i} p^t_j$ for $\tau_k > y_i$, and zero otherwise. Thus the unit of probability mass of each censored subject is \emph{redistributed to the right}, among the later event times and proportionally to the current estimate; this is Efron's algorithm~\cite{Efron-67}. In the language of Section~\ref{subsec:sampling}, each censored subject is replaced by fake lifetimes drawn from $p^t$ conditioned on exceeding $y_i$.

\emph{M-step.} With $d_k$ the number of events at $\tau_k$, $Q(p; p^t) = \sum_k n^t_k \ln p_k$ with $n^t_k = d_k + \sum_{i:\,\delta_i = 0} w^t_{ik}$, which is maximized by $p^{t+1}_k = n^t_k / n$.

\emph{Data.} The six subjects of Section~\ref{subsec:sampling}, with times $2,\ 3^+,\ 5,\ 6^+,\ 8,\ 9$ (the ``$+$'' marks censoring), so $\tau = (2, 5, 8, 9)$, and the initial guess is $p^0 = (\tfrac14, \tfrac14, \tfrac14, \tfrac14)$.

\begin{figure}
\begin{center}
\begin{tikzpicture}
\begin{axis}[
  width=0.98\columnwidth, height=5.4cm, font=\footnotesize,
  axis line style={axiscol}, tick style={axiscol},
  xlabel={time $\tau$}, ylabel={$\hat S_t(\tau)$}, ymin=0, ymax=1.05, xmin=0, xmax=10, legend pos=north east, legend style={font=\scriptsize, draw=none, fill=none}
]
\addplot[const plot, dotted, line width=1.1pt, color=qcol2] coordinates {(0,1) (2,0.75) (5,0.5) (8,0.25) (9,0) (10,0)};
\addlegendentry{$t=0$}
\addplot[const plot, dashed, line width=1.1pt, color=qcol] coordinates {(0,1) (2,0.833333) (5,0.611111) (8,0.305556) (9,0) (10,0)};
\addlegendentry{$t=1$}
\addplot[const plot, solid, line width=1.1pt, color=thetacol] coordinates {(0,1) (2,0.833333) (5,0.624444) (8,0.312222) (9,0) (10,0)};
\addlegendentry{$t=3$}
\addplot[const plot, black, line width=0.7pt, densely dashed] coordinates {(0,1) (2,0.833333) (5,0.625) (8,0.3125) (9,0) (10,0)};
\addlegendentry{Kaplan--Meier}
\addplot[only marks, mark=+, mark size=3pt, black, forget plot] coordinates {(3,0.03) (6,0.03)};
\end{axis}
\end{tikzpicture}
\end{center}
\caption{Survival function estimated by EM after $t = 0, 1, 3$ iterations (starting from the uniform pmf) and the Kaplan--Meier estimator. The ``$+$'' marks indicate the censored subjects.}
\label{fig:km_survival}
\end{figure}
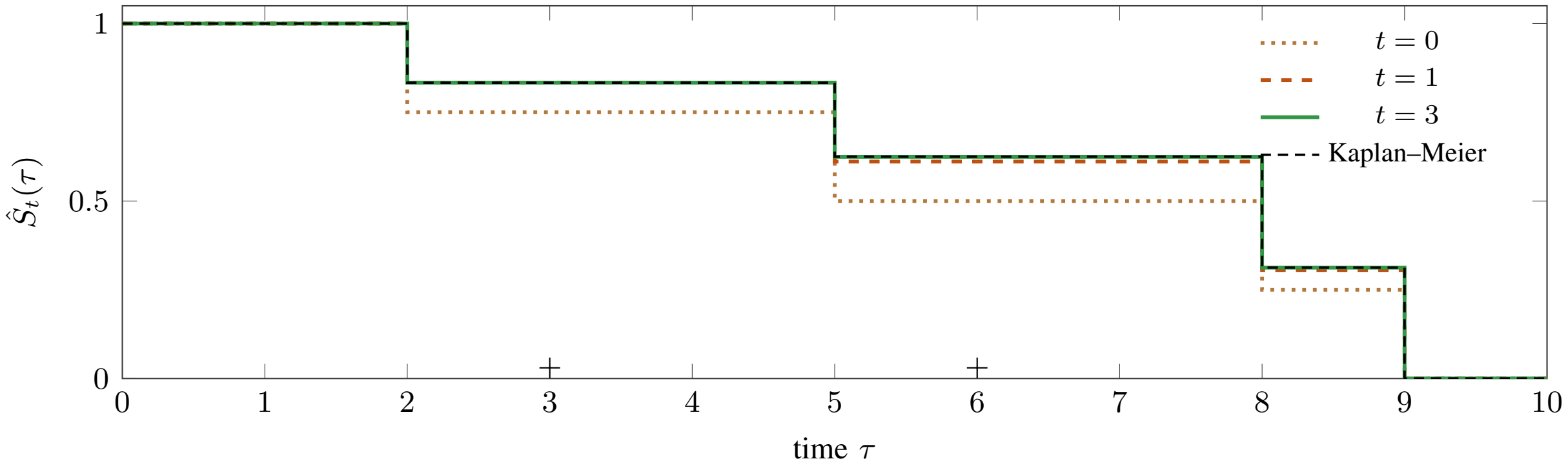

\emph{Iteration by hand.} As in Section~\ref{subsec:sampling}, the subjects $3^+$ and $6^+$ spread their mass as $(0, \tfrac13, \tfrac13, \tfrac13)$ and $(0, 0, \tfrac12, \tfrac12)$, hence $n^0 = (1,\ \tfrac43,\ \tfrac{11}{6},\ \tfrac{11}{6})$ and
\[
p^1 = \bigl(\tfrac16,\ \tfrac29,\ \tfrac{11}{36},\ \tfrac{11}{36}\bigr) \approx (0.167,\ 0.222,\ 0.306,\ 0.306).
\]
Repeating with $p^1$, the weights of $3^+$ become $(\tfrac{8}{30}, \tfrac{11}{30}, \tfrac{11}{30})$ and $p^2 = (\tfrac16, \tfrac{19}{90}, \tfrac{14}{45}, \tfrac{14}{45})$. The iteration converges (after about five steps, under the criterion $|\ell(p^{t+1}) - \ell(p^t)| < 10^{-6}$) to $p = (\tfrac16, \tfrac{5}{24}, \tfrac{5}{16}, \tfrac{5}{16})$, which is a fixed point: its weights for $3^+$ are $(\tfrac14, \tfrac38, \tfrac38)$, giving $n = (1, \tfrac54, \tfrac{15}{8}, \tfrac{15}{8})$ and $p = n/6$ again. The corresponding survival function is $\hat S(\tau_k) = 1 - \sum_{j \le k} p_j = (\tfrac56, \tfrac58, \tfrac{5}{16}, 0)$. %coincides with the product-limit formula $\prod_{\tau_j \le \tau_k} (1 - d_j/r_j)$, with $r_j$ the number of subjects at risk at $\tau_j$, \eg, $\hat S(5) = (1-\tfrac16)(1-\tfrac14) = \tfrac58$.
Figure~\ref{fig:km_survival} shows how the iterates approach the KM curve.

\emph{Self-consistency and coding.} KM is exactly the fixed point $p^{t+1} = p^t$ of Section~\ref{subsec:self-consistency}; this is the original sense in which Efron~\cite{Efron-67} used the term \emph{self-consistent}. 
In coding terms, apart from the cost of describing the censoring mechanism, $-\ell(p)/\ln 2$ is the number of bits needed to describe the observed event times and, for censored subjects, the fact that they survived beyond $y_i$, using a code designed for $p$.
%In coding terms, $-\ell(p)/\ln 2$ is the number of bits needed to describe the observed data, \ie, the event times and, for censored subjects, the fact that they survived beyond $y_i$, with a code designed for $p$.
EM shortens this description at every iteration: from $9.415$ bits ($\ell = -6.526$ nats) for the uniform pmf $p^0$, to $9.149$ bits for $p^1$, and to $9.145$ bits ($\ell = -6.339$ nats) for $p^2$ and for KM.

\begin{figure}
\begin{center}
\begin{tikzpicture}
\begin{axis}[
  width=0.98\columnwidth, height=5.4cm, font=\footnotesize,
  axis line style={axiscol}, tick style={axiscol},
  xlabel={$s$, where $p(s)=p^0+s\,(p^1-p^0)$}, ylabel={log-likelihood}, legend pos=south east, legend style={font=\scriptsize, draw=none, fill=none}, ymax=-6.3
]
\addplot[smooth, likcol, line width=1.6pt] coordinates {(-0.5,-6.7283) (-0.45763,-6.70836) (-0.41525,-6.68895) (-0.37288,-6.67006) (-0.33051,-6.65169) (-0.28814,-6.63384) (-0.24576,-6.6165) (-0.20339,-6.59967) (-0.16102,-6.58336) (-0.11864,-6.56755) (-0.076271,-6.55226) (-0.033898,-6.53747) (0.0084746,-6.52319) (0.050847,-6.50942) (0.09322,-6.49617) (0.13559,-6.48342) (0.17797,-6.47119) (0.22034,-6.45948) (0.26271,-6.44828) (0.30508,-6.43761) (0.34746,-6.42746) (0.38983,-6.41784) (0.4322,-6.40875) (0.47458,-6.40021) (0.51695,-6.3922) (0.55932,-6.38475) (0.60169,-6.37785) (0.64407,-6.37152) (0.68644,-6.36576) (0.72881,-6.36057) (0.77119,-6.35598) (0.81356,-6.352) (0.85593,-6.34862) (0.89831,-6.34586) (0.94068,-6.34375) (0.98305,-6.34228) (1.0254,-6.34148) (1.0678,-6.34137) (1.1102,-6.34195) (1.1525,-6.34326) (1.1949,-6.34531) (1.2373,-6.34812) (1.2797,-6.35172) (1.322,-6.35613) (1.3644,-6.36139) (1.4068,-6.36753) (1.4492,-6.37457) (1.4915,-6.38256) (1.5339,-6.39154) (1.5763,-6.40155) (1.6186,-6.41264) (1.661,-6.42487) (1.7034,-6.43829) (1.7458,-6.45297) (1.7881,-6.46897) (1.8305,-6.48639) (1.8729,-6.5053) (1.9153,-6.52581) (1.9576,-6.54803) (2,-6.57209)};
\addlegendentry{$\ell(p)$}
\addplot[smooth, dashed, color=qcol, line width=1.2pt] coordinates {(-0.5,-6.73164) (-0.45763,-6.71114) (-0.41525,-6.69122) (-0.37288,-6.67188) (-0.33051,-6.65311) (-0.28814,-6.63491) (-0.24576,-6.61727) (-0.20339,-6.6002) (-0.16102,-6.58369) (-0.11864,-6.56773) (-0.076271,-6.55233) (-0.033898,-6.53748) (0.0084746,-6.52319) (0.050847,-6.50946) (0.09322,-6.49627) (0.13559,-6.48365) (0.17797,-6.47158) (0.22034,-6.46006) (0.26271,-6.4491) (0.30508,-6.43871) (0.34746,-6.42888) (0.38983,-6.41962) (0.4322,-6.41093) (0.47458,-6.40281) (0.51695,-6.39527) (0.55932,-6.38832) (0.60169,-6.38197) (0.64407,-6.37621) (0.68644,-6.37106) (0.72881,-6.36652) (0.77119,-6.36261) (0.81356,-6.35933) (0.85593,-6.35669) (0.89831,-6.35472) (0.94068,-6.35341) (0.98305,-6.35278) (1.0254,-6.35285) (1.0678,-6.35364) (1.1102,-6.35515) (1.1525,-6.35742) (1.1949,-6.36046) (1.2373,-6.36429) (1.2797,-6.36894) (1.322,-6.37443) (1.3644,-6.3808) (1.4068,-6.38807) (1.4492,-6.39628) (1.4915,-6.40546) (1.5339,-6.41566) (1.5763,-6.42691) (1.6186,-6.43928) (1.661,-6.4528) (1.7034,-6.46755) (1.7458,-6.48358) (1.7881,-6.50097) (1.8305,-6.51979) (1.8729,-6.54014) (1.9153,-6.56211) (1.9576,-6.58582) (2,-6.61138)};
\addlegendentry{$Q(p;p^0)+H_0$}
\addplot[only marks, mark=*, mark size=2.2pt, thetacol, forget plot] coordinates {(0.0,-6.52601)};
\addplot[smooth, dotted, color=qcol2, line width=1.4pt] coordinates {(-0.5,-6.75348) (-0.45763,-6.73199) (-0.41525,-6.71107) (-0.37288,-6.69074) (-0.33051,-6.67099) (-0.28814,-6.65181) (-0.24576,-6.6332) (-0.20339,-6.61516) (-0.16102,-6.59769) (-0.11864,-6.58077) (-0.076271,-6.56442) (-0.033898,-6.54863) (0.0084746,-6.53339) (0.050847,-6.51872) (0.09322,-6.5046) (0.13559,-6.49104) (0.17797,-6.47805) (0.22034,-6.46561) (0.26271,-6.45374) (0.30508,-6.44243) (0.34746,-6.43169) (0.38983,-6.42152) (0.4322,-6.41192) (0.47458,-6.4029) (0.51695,-6.39447) (0.55932,-6.38663) (0.60169,-6.37938) (0.64407,-6.37273) (0.68644,-6.36669) (0.72881,-6.36127) (0.77119,-6.35648) (0.81356,-6.35232) (0.85593,-6.34881) (0.89831,-6.34596) (0.94068,-6.34378) (0.98305,-6.34229) (1.0254,-6.34149) (1.0678,-6.34141) (1.1102,-6.34206) (1.1525,-6.34347) (1.1949,-6.34565) (1.2373,-6.34862) (1.2797,-6.35242) (1.322,-6.35706) (1.3644,-6.36257) (1.4068,-6.36899) (1.4492,-6.37635) (1.4915,-6.38468) (1.5339,-6.39403) (1.5763,-6.40445) (1.6186,-6.41597) (1.661,-6.42865) (1.7034,-6.44255) (1.7458,-6.45774) (1.7881,-6.47429) (1.8305,-6.49227) (1.8729,-6.51178) (1.9153,-6.53291) (1.9576,-6.55577) (2,-6.5805)};
\addlegendentry{$Q(p;p^1)+H_1$}
\addplot[only marks, mark=*, mark size=2.2pt, thetacol, forget plot] coordinates {(1.0,-6.34188)};
\end{axis}
\end{tikzpicture}
\end{center}
\caption{Kaplan--Meier example: the log-likelihood $\ell$ and the lower bounds $Q(p;p^t)+H_t$, $t=0,1$, along the line $p(s) = p^0 + s\,(p^1 - p^0)$. The dots mark $p^0$ ($s=0$) and $p^1$ ($s=1$). The bounds touch $\ell$ at $p^t$ and never exceed it (Section~\ref{subsec:lower_bound}).}
\label{fig:km_bound}
\end{figure}
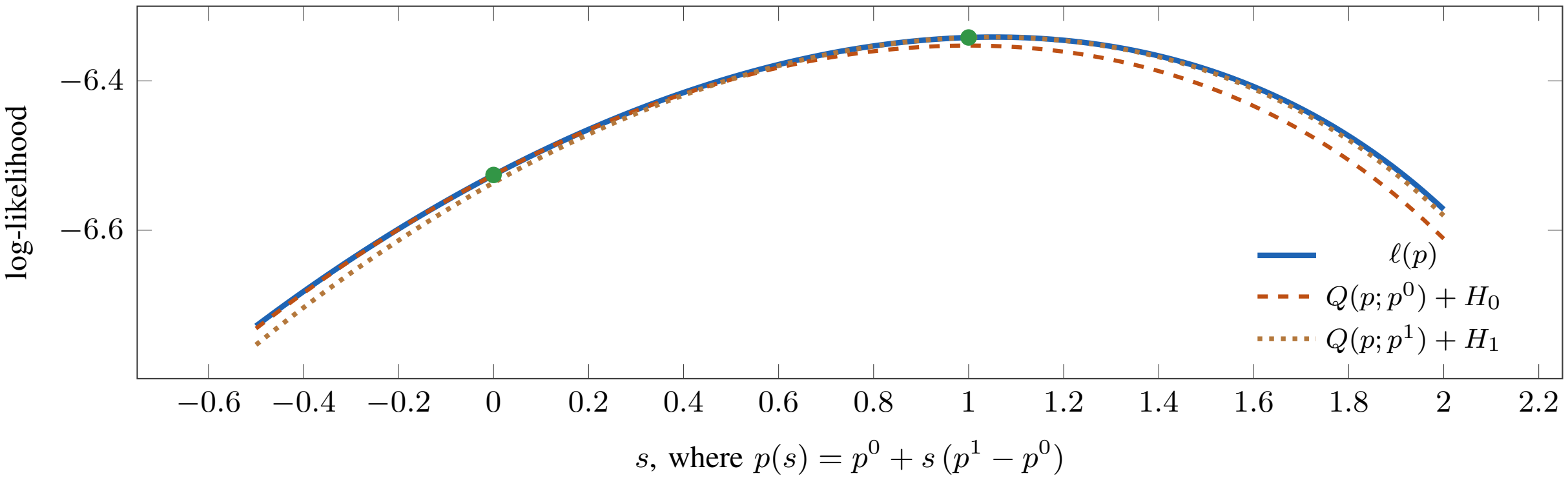

The lower bound of Section~\ref{subsec:lower_bound} can also be checked by hand at $p^0$. Here, $Q(p^0; p^0) = 6 \ln \tfrac14$, and the entropy of the posterior pmfs is $H_0 = -\sum_{i:\,\delta_i=0}\sum_k w^0_{ik} \ln w^0_{ik} = \ln 3 + \ln 2 = \ln 6$ nats, \ie, the $\log_2 6$ bits given back in the bits-back example of Section~\ref{subsec:coding}. Hence, $Q(p^0;p^0) + H_0 = -6.526 = \ell(p^0)$. Figure~\ref{fig:km_bound} shows $Q(p; p^t) + H_t$ and $\ell(p)$ along the line through $p^0$ and $p^1$: the bound is tight at $p^t$ and never exceeds $\ell$.

%---------------------------------------------------------------

\subsection{Blind gain and noise estimation in a receiver} \label{subsec:bpsk}

A transmitter sends independent, equiprobable bits $s_i \in \{-1, +1\}$ over a channel with additive white Gaussian noise, independent of the transmitted bits. The receiver observes
\[
y_i = h s_i + v_i, \qquad v_i \sim \mathcal{N}(0, \sigma^2), \quad i = 1, \dots, n.
\]
The channel gain $h$ and the noise variance $\sigma^2$ must be estimated (\ie, $\theta = (h, \sigma^2)$) without knowing the bits, which play the role of the latent variables $z_i = s_i$. The log-likelihood is that of a mixture of two Gaussians with means $\pm h$; since $(h, \sigma^2)$ and $(-h, \sigma^2)$ give the same likelihood, the sign of $h$ cannot be identified, and we restrict the model to $h > 0$, which makes it identifiable.

\emph{E-step.} The posterior of a bit is summarized by its mean, or \emph{soft bit},
\[
\hat s^t_i = \E\{s_i | y_i; \theta_t\} = \tanh(h_t y_i / \sigma_t^2).
\]

\emph{M-step.} If the bits were known, ML would correlate $y_i$ with $s_i$. EM does the same with the soft bits:
\[
h_{t+1} = \frac1n \sum_{i=1}^n y_i \hat s^t_i, \qquad
\sigma^2_{t+1} = \frac1n \sum_{i=1}^n y_i^2 - h_{t+1}^2.
\]

\emph{Coding interpretation.} To describe $y_i$ through $s_i$, Alice spends one bit on $s_i$ and then encodes $y_i$ given $s_i$. She gets back $H(S_i \mid Y_i = y_i)$ bits, the receiver's remaining doubt about the transmitted bit. 
Averaging over the observations, the net cost of describing the latent variable is $1 - H(S_i|Y_i)=I(S_i;Y_i)$ bits, the mutual information between the transmitted bit and the received sample.
%The net cost of the latent variable, $1 - H(s_i|y_i)$ bits, is on average the information that $y_i$ carries about $s_i$.

\emph{Experiment.} We simulate $n = 100\,000$ samples with $h = 1$ at signal-to-noise ratios (SNR) $h^2/\sigma^2$ of $6$, $0$ and $-3$~dB, and start EM from $(h_0, \sigma_0^2) = (0.5, 1)$. The estimates $(\hat h, \hat\sigma^2)$ are $(0.998, 0.252)$, $(0.996, 1.003)$ and $(0.988, 2.013)$, close to the true values $(1, 0.251)$, $(1, 1)$ and $(1, 1.995)$. 
In all three experiments, the likelihood increases monotonically, and the limiting estimates agree with those obtained by direct numerical maximization of $\ell(\theta)$.
%The likelihood increases at every iteration, and the limits agree with a direct numerical maximization of $\ell(\theta)$.

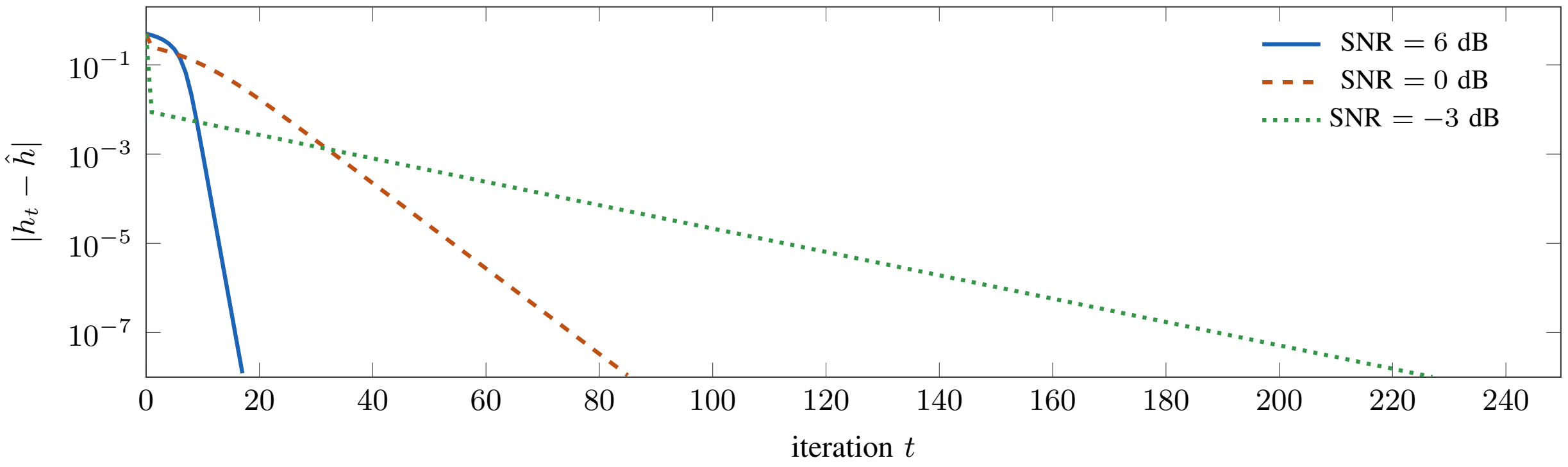
\begin{figure}
\begin{center}
\begin{tikzpicture}
\begin{semilogyaxis}[
  width=0.98\columnwidth, height=5.4cm, font=\footnotesize,
  axis line style={axiscol}, tick style={axiscol},
  xlabel={iteration $t$}, ylabel={$|h_t-\hat h|$}, xmin=0, ymin=1e-8, ymax=2,
  legend pos=north east, legend style={font=\scriptsize, draw=none, fill=none}
]
\addplot[solid, color=likcol, line width=1.2pt] coordinates {(0,0.4985) (1,0.4621) (2,0.418) (3,0.3646) (4,0.3002) (5,0.2242) (6,0.1412) (7,0.06666) (8,0.02128) (9,0.004966) (10,0.001022) (11,0.0002038) (12,4.037e-05) (13,7.988e-06) (14,1.58e-06) (15,3.126e-07) (16,6.183e-08) (17,1.223e-08)};
\addlegendentry{SNR $=6$ dB}
\addplot[dashed, color=qcol, line width=1.2pt] coordinates {(0,0.4965) (1,0.2488) (2,0.2316) (3,0.2143) (4,0.1968) (5,0.1795) (6,0.1623) (7,0.1456) (8,0.1294) (9,0.1141) (10,0.09961) (11,0.08621) (12,0.07396) (13,0.06293) (14,0.05312) (15,0.04452) (16,0.03706) (17,0.03068) (18,0.02526) (19,0.02071) (20,0.01692) (21,0.01377) (22,0.01118) (23,0.009062) (24,0.007328) (25,0.005917) (26,0.004772) (27,0.003845) (28,0.003095) (29,0.00249) (30,0.002002) (31,0.001609) (32,0.001292) (33,0.001038) (34,0.0008336) (35,0.0006692) (36,0.0005372) (37,0.0004312) (38,0.000346) (39,0.0002777) (40,0.0002228) (41,0.0001788) (42,0.0001435) (43,0.0001151) (44,9.235e-05) (45,7.409e-05) (46,5.944e-05) (47,4.769e-05) (48,3.826e-05) (49,3.069e-05) (50,2.462e-05) (51,1.976e-05) (52,1.585e-05) (53,1.271e-05) (54,1.02e-05) (55,8.183e-06) (56,6.565e-06) (57,5.267e-06) (58,4.225e-06) (59,3.389e-06) (60,2.719e-06) (61,2.181e-06) (62,1.75e-06) (63,1.404e-06) (64,1.126e-06) (65,9.036e-07) (66,7.249e-07) (67,5.815e-07) (68,4.665e-07) (69,3.743e-07) (70,3.002e-07) (71,2.409e-07) (72,1.932e-07) (73,1.55e-07) (74,1.244e-07) (75,9.976e-08) (76,8.003e-08) (77,6.421e-08) (78,5.151e-08) (79,4.132e-08) (80,3.315e-08) (81,2.659e-08) (82,2.133e-08) (83,1.711e-08) (84,1.373e-08) (85,1.101e-08)};
\addlegendentry{SNR $=0$ dB}
\addplot[dotted, color=thetacol, line width=1.2pt] coordinates {(0,0.4883) (1,0.008668) (2,0.008144) (3,0.007652) (4,0.007191) (5,0.006758) (6,0.006352) (7,0.005971) (8,0.005614) (9,0.005278) (10,0.004963) (11,0.004667) (12,0.004389) (13,0.004128) (14,0.003882) (15,0.003652) (16,0.003435) (17,0.003231) (18,0.00304) (19,0.00286) (20,0.002691) (21,0.002532) (22,0.002382) (23,0.002241) (24,0.002109) (25,0.001985) (26,0.001868) (27,0.001758) (28,0.001654) (29,0.001557) (30,0.001465) (31,0.001379) (32,0.001298) (33,0.001221) (34,0.00115) (35,0.001082) (36,0.001019) (37,0.0009587) (38,0.0009024) (39,0.0008494) (40,0.0007995) (41,0.0007526) (42,0.0007084) (43,0.0006669) (44,0.0006278) (45,0.0005909) (46,0.0005563) (47,0.0005237) (48,0.000493) (49,0.0004641) (50,0.0004369) (51,0.0004113) (52,0.0003872) (53,0.0003645) (54,0.0003431) (55,0.000323) (56,0.0003041) (57,0.0002863) (58,0.0002695) (59,0.0002537) (60,0.0002389) (61,0.0002249) (62,0.0002117) (63,0.0001993) (64,0.0001876) (65,0.0001767) (66,0.0001663) (67,0.0001566) (68,0.0001474) (69,0.0001388) (70,0.0001307) (71,0.000123) (72,0.0001158) (73,0.000109) (74,0.0001026) (75,9.664e-05) (76,9.098e-05) (77,8.566e-05) (78,8.065e-05) (79,7.593e-05) (80,7.148e-05) (81,6.73e-05) (82,6.336e-05) (83,5.965e-05) (84,5.616e-05) (85,5.287e-05) (86,4.978e-05) (87,4.687e-05) (88,4.412e-05) (89,4.154e-05) (90,3.911e-05) (91,3.682e-05) (92,3.467e-05) (93,3.264e-05) (94,3.073e-05) (95,2.893e-05) (96,2.724e-05) (97,2.564e-05) (98,2.414e-05) (99,2.273e-05) (100,2.14e-05) (101,2.015e-05) (102,1.897e-05) (103,1.786e-05) (104,1.682e-05) (105,1.583e-05) (106,1.49e-05) (107,1.403e-05) (108,1.321e-05) (109,1.244e-05) (110,1.171e-05) (111,1.103e-05) (112,1.038e-05) (113,9.773e-06) (114,9.201e-06) (115,8.663e-06) (116,8.156e-06) (117,7.679e-06) (118,7.23e-06) (119,6.807e-06) (120,6.408e-06) (121,6.033e-06) (122,5.68e-06) (123,5.348e-06) (124,5.035e-06) (125,4.741e-06) (126,4.463e-06) (127,4.202e-06) (128,3.956e-06) (129,3.725e-06) (130,3.507e-06) (131,3.302e-06) (132,3.108e-06) (133,2.927e-06) (134,2.755e-06) (135,2.594e-06) (136,2.442e-06) (137,2.299e-06) (138,2.165e-06) (139,2.038e-06) (140,1.919e-06) (141,1.807e-06) (142,1.701e-06) (143,1.601e-06) (144,1.508e-06) (145,1.42e-06) (146,1.336e-06) (147,1.258e-06) (148,1.185e-06) (149,1.115e-06) (150,1.05e-06) (151,9.887e-07) (152,9.308e-07) (153,8.764e-07) (154,8.251e-07) (155,7.768e-07) (156,7.314e-07) (157,6.886e-07) (158,6.483e-07) (159,6.103e-07) (160,5.746e-07) (161,5.41e-07) (162,5.094e-07) (163,4.796e-07) (164,4.515e-07) (165,4.251e-07) (166,4.002e-07) (167,3.768e-07) (168,3.548e-07) (169,3.34e-07) (170,3.145e-07) (171,2.961e-07) (172,2.787e-07) (173,2.624e-07) (174,2.471e-07) (175,2.326e-07) (176,2.19e-07) (177,2.062e-07) (178,1.941e-07) (179,1.828e-07) (180,1.721e-07) (181,1.62e-07) (182,1.525e-07) (183,1.436e-07) (184,1.352e-07) (185,1.273e-07) (186,1.198e-07) (187,1.128e-07) (188,1.062e-07) (189,1e-07) (190,9.416e-08) (191,8.865e-08) (192,8.346e-08) (193,7.858e-08) (194,7.398e-08) (195,6.965e-08) (196,6.558e-08) (197,6.174e-08) (198,5.813e-08) (199,5.472e-08) (200,5.152e-08) (201,4.851e-08) (202,4.567e-08) (203,4.3e-08) (204,4.048e-08) (205,3.811e-08) (206,3.588e-08) (207,3.378e-08) (208,3.18e-08) (209,2.994e-08) (210,2.819e-08) (211,2.654e-08) (212,2.499e-08) (213,2.353e-08) (214,2.215e-08) (215,2.085e-08) (216,1.963e-08) (217,1.848e-08) (218,1.74e-08) (219,1.638e-08) (220,1.542e-08) (221,1.452e-08) (222,1.367e-08) (223,1.287e-08) (224,1.212e-08) (225,1.141e-08) (226,1.074e-08) (227,1.011e-08)};
\addlegendentry{SNR $=-3$ dB}
\end{semilogyaxis}
\end{tikzpicture}
\end{center}
\caption{Receiver example ($n = 100\,000$): distance of the EM iterate $h_t$ to its limit $\hat h$. The straight lines on the logarithmic scale show linear convergence, which is slower at low SNR.}
\label{fig:bpsk_convergence}
\end{figure}

Figure~\ref{fig:bpsk_convergence} shows that EM converges linearly, and that it slows down as the noise increases: reaching $|h_t - \hat h| < 10^{-6}$ takes $15$, $65$ and $151$ iterations. Near $\hat\theta$, the error shrinks at each iteration by a factor of $0.198$, $0.802$ and $0.941$, respectively.

These factors are the asymptotic contraction ratios of the error, which the first-order approximation \eqref{eq:vector_rate} of Section~\ref{subsec:lower_bound} predicts as the largest eigenvalue of $(\mathcal{I}_o+\mathcal{I}_m)^{-1}\mathcal{I}_m$. With $a_i := h y_i/\sigma^2$, the posterior of $s_i$ is $p(s_i|y_i;\theta) \propto e^{s_i a_i}$, and the missing information has the closed form
\[
\mathcal{I}_m(\theta) = \sum_{i=1}^n \operatorname{Var}\{s_i|y_i;\theta\}\, \nabla_\theta a_i \nabla_\theta a_i^{\mathsf T},
\]
where $\operatorname{Var}\{s_i|y_i;\theta\} = 1 - \tanh^2 a_i$ measures the receiver's remaining doubt about bit $i$. Computing $\mathcal{I}_o$ by numerical differentiation of $\ell$ at $\hat\theta$, the largest eigenvalue of $(\mathcal{I}_o+\mathcal{I}_m)^{-1}\mathcal{I}_m$ is $0.198$, $0.802$ and $0.941$, equal to the measured contraction factors to all digits shown; the Hessian of $Q$ also matches \eqref{eq:missing_info} to a relative error below $10^{-7}$. 
In coding terms, more noise means greater uncertainty about the transmitted bits. Consequently, the number of bits given back increases from $0.09$ to $0.52$ and $0.72$ bits per sample, on average. At the same time, the fraction of missing information increases, the lower bound becomes narrower relative to the likelihood, and EM converges more slowly.
%In coding terms, more noise means more doubt about the transmitted bits, and hence both more bits given back, on average $0.09$, $0.52$ and $0.72$ per sample, and more missing information: the lower bound becomes narrower, and EM learns less from each E-step.

\emph{Saddle points.} The value $h = 0$ lies outside the identifiable model $h > 0$. To study it, we extend the model to all real $h$, where $\ell$ is even in $h$ and the EM iterations are still well defined. If EM is started at $h_0 = 0$, every soft bit is zero and the iteration never leaves $h = 0$. 
Let $m_k:=n^{-1}\sum_i y_i^k$. The gradient of $\ell$ vanishes at $(0,m_2)$. In all three experiments, this point is a saddle point. Indeed, a fourth-order Taylor expansion shows that $\ell$ decreases locally when only $h$ is varied, whereas it increases locally along the curve $\sigma^2=m_2-h^2$ whenever $m_4<3m_2^2$, a condition satisfied in all three cases. 
%The gradient of $\ell$ vanishes at $(0, \frac1n \sum_i y_i^2)$, but, in the extended model, this point is a saddle point rather than a maximum: $\ell$ decreases when only $h$ is changed, and increases along the curve $\sigma^2 = \frac1n \sum_i y_i^2 - h^2$, which leads to the maxima at $\pm\hat h$.
This example illustrates that a self-consistent estimate may be a saddle point, highlighting the importance of initialization in EM.
%This illustrates that self-consistency guarantees only stationarity of the estimate, so the initial guess matters.

%====================================

\section{What we have learned}
\label{secwhat}
The EM algorithm can be understood in terms of data compression. By the MDL principle, ML looks for the code that describes the observed data with the fewest bits. 
When latent variables make this description hard to compute, EM takes a detour. It averages over possible completions of the data according to the posterior distribution of the latent variables at the current estimate (the E-step), and then designs the code that best compresses the completed data on average (the M-step, which maximizes $Q$). 
%When latent variables make this description hard to compute, EM takes a detour: it fills in the latent variables by sampling them from their posterior at the current estimate (the E-step, or fake-data principle), and then designs the best code for the completed data (the M-step, which maximizes $Q$).
The remarkable feature of this detour is that it need not cost any extra bits. The excess length of the bits-back code over the ideal code for the observed data is exactly a Kullback--Leibler divergence, which vanishes when the latent variables are selected according to their posterior under the coding model.
%The detour does not cost anything, because the bits spent on the latent variables can be given back: the resulting bits-back code is longer than the ideal code for the observed data only by a Kullback--Leibler divergence, which vanishes when the latent variables are drawn from their posterior.
This single identity explains the specific form of $Q$; the fact that $Q$, plus the entropy of the posterior, lower bounds the log-likelihood and touches it at the current estimate; the monotone increase of the likelihood; and the fact that the fixed points of EM are stationary points (not necessarily maxima) of the likelihood. 
It also explains why EM can be slow. When the latent variables carry most of the information about the parameters, the bound is narrow relative to the likelihood, the fraction of missing information is close to one, and each iteration removes only a small fraction of the remaining error near the maximum.
%It also explains when EM is slow: when the latent variables carry much information that the observations do not reveal, the bound is narrow, the fraction of missing information $\lambda$ is close to one, and each iteration reduces the error only by the factor $\lambda$.
Finally, the same interpretation applies beyond EM: restricting how the latent variables are selected gives variational EM, and also charging for the description of the parameters gives variational Bayes.
%We hope the reader takes away a useful heuristic for designing estimation algorithms: when a likelihood is hard to evaluate, ask how the data could be compressed if some hidden quantity were known, and which bits of that description could be given back.

%====================================

\section*{Acknowledgment}

This work was supported in part by the Swedish Research Council under contract number 2023-0517, the Wallenberg AI, Autonomous Systems and Software Program (WASP), and the Swedish Civil Defence and Resilience Agency (Project MAD-VAMCHS).

During the preparation of this work the authors used Claude (Anthropic) to create the numerical examples, generate all figures, and improve the language of the manuscript. After using this tool, the authors reviewed and edited the content as needed, and take full responsibility for the content of the publication.

%====================================

\section*{Authors} \label{sec:author}

\emph{\textbf{Cristian R. Rojas}} (crro@kth.se) received the M.S. degree in electronics engineering from the Universidad Técnica Federico Santa María, Valparaíso, Chile, in 2004, and the Ph.D. degree in electrical engineering from The University of Newcastle, NSW, Australia, in 2008. He is a Professor of Automatic Control at the School of Electrical Engineering and Computer Science, KTH Royal Institute of Technology, Stockholm, Sweden, which he joined in 2008. His research interests include system identification, signal processing, and machine learning. He is an IEEE Senior Member, and has served as Associate Editor for \emph{Automatica} and the \emph{IEEE Control Systems Letters}.

\emph{\textbf{Olga Varlakova}} (olga.varlakova@gmail.com) received her master's degree in economics from Kurgan University, Russia, in 2004, and her B.Sc. degree in statistics and economics from Stockholm University, Sweden, in 2016. She is a data scientist based in Stockholm, Sweden. She previously worked on statistical methodology for the Consumer Price Index at Statistics Sweden and on machine learning at Ericsson and Arrive. Her research interests include statistical model validation, time-series analysis, survival analysis, and their business applications.

%====================================

\bibliographystyle{IEEEbib}
\bibliography{cristian}

% Sidebars
\setcounter{equation}{0}
\renewcommand{\theequation}{S\arabic{equation}}
\setcounter{table}{0}
\renewcommand{\thetable}{S\arabic{table}}
\setcounter{figure}{0}
\renewcommand{\thefigure}{S\arabic{figure}}

\section[Some information theory]{Sidebar: Some information theory}
\label{sidebar-SIT}

\setcounter{thm}{0}\renewcommand{\thethm}{S\arabic{thm}}
\setcounter{lem}{0}\renewcommand{\thelem}{S\arabic{lem}}
\setcounter{cor}{0}\renewcommand{\thecor}{S\arabic{cor}}

This sidebar summarizes the results from information theory used in this note, all of which concern lossless compression. We consider finite alphabets and binary prefix codes (defined below). When constructing a code for a pmf, we restrict the alphabet to its support. 
We use ideal code lengths of $-\log p(x)$ bits for a symbol $x$ of probability $p(x)$. These lengths are attained exactly by a binary prefix code when the probabilities are powers of $\tfrac12$, \ie, of the form $2^{-k}$ (\emph{dyadic} pmfs). For general pmfs, the average redundancy can be made smaller than one bit per block of symbols.
%Statements claimed to hold exactly assume that all probabilities are powers of $2$ (\ie, that the pmfs are \emph{dyadic}); otherwise, they hold approximately, up to at most one bit per block of symbols.
More details can be found in~\cite{MacKay-03}. Throughout, $\log$ denotes $\log_2$, so information is measured in \emph{bits}; using $\ln$ instead measures it in \emph{nats}, as in parts of the main text.

\begin{figure}
\begin{center}
\begin{tikzpicture}[scale=0.9, transform shape,
  >=Stealth, line cap=round, line join=round,
  inner/.style={circle, draw=modelcol!80!black, fill=bgmodel, line width=1.1pt,
                minimum size=0.75cm, font=\small},
  leaf/.style={rectangle, rounded corners=3pt, draw=codecol!70, fill=bgbits,
               line width=1.0pt, font=\small, align=center, minimum height=0.8cm},
  edge/.style={line width=1.1pt, color=arrowgray},
  lab/.style={font=\small, color=black!70},
]
% Tree
\node[inner] (r)  at (0, 0)      {$1$};
\node[leaf]  (a)  at (-1.6,-1.3) {$a$: \texttt{0}\\[-1pt] $p = \tfrac12$};
\node[inner] (n1) at (1.6,-1.3)  {$\tfrac12$};
\node[leaf]  (b)  at (0.3,-2.6)  {$b$: \texttt{10}\\[-1pt] $p = \tfrac14$};
\node[inner] (n2) at (2.9,-2.6)  {$\tfrac14$};
\node[leaf]  (c)  at (1.6,-3.9)  {$c$: \texttt{110}\\[-1pt] $p = \tfrac18$};
\node[leaf]  (d)  at (4.2,-3.9)  {$d$: \texttt{111}\\[-1pt] $p = \tfrac18$};
\draw[edge] (r) -- node[lab, above left]  {0} (a);
\draw[edge] (r) -- node[lab, above right] {1} (n1);
\draw[edge] (n1) -- node[lab, above left]  {0} (b);
\draw[edge] (n1) -- node[lab, above right] {1} (n2);
\draw[edge] (n2) -- node[lab, above left]  {0} (c);
\draw[edge] (n2) -- node[lab, above right] {1} (d);

% Dyadic intervals: [0,1) mapped to x in [-2.4, 4.8] (width 7.2)
\def\y{-5.4}
\foreach \xa/\xb/\name in {-2.4/1.2/a, 1.2/3.0/b, 3.0/3.9/c, 3.9/4.8/d} {
  \draw[codecol!70, fill=bgbits, line width=1.0pt] (\xa,\y) rectangle (\xb,\y+0.5);
  \node[font=\small] at ({(\xa+\xb)/2}, \y+0.25) {$\name$};
}
\foreach \x/\t in {-2.4/0, 1.2/\tfrac12, 3.0/\tfrac34, 3.9/\tfrac78, 4.8/1} {
  \node[font=\footnotesize, below] at (\x, \y) {$\t$};
}
\end{tikzpicture}
\end{center}
\caption{The complete prefix code $c(a) = \texttt{0}$, $c(b) = \texttt{10}$, $c(c) = \texttt{110}$, $c(d) = \texttt{111}$ (for an alphabet $\mathcal{X} = \{a, b, c, d\}$), matched to the dyadic pmf $p = (\tfrac12, \tfrac14, \tfrac18, \tfrac18)$, drawn as a binary tree (top) and as dyadic intervals of $[0,1)$ (bottom). 
The number at each internal node is the probability of reaching it when encoding $X\sim p$. At depth $k$, this probability is $2^{-k}$.
%The number at each internal node is the probability that the codeword of $X \sim p$ begins with the string leading to that node, which is always $2^{-\text{depth}}$ (Lemma~\ref{lem:fair_bits}).
Here, $\E\{l(X)\} = H(X) = 1.75$ bits.}
\label{fig:code_tree}
\end{figure}
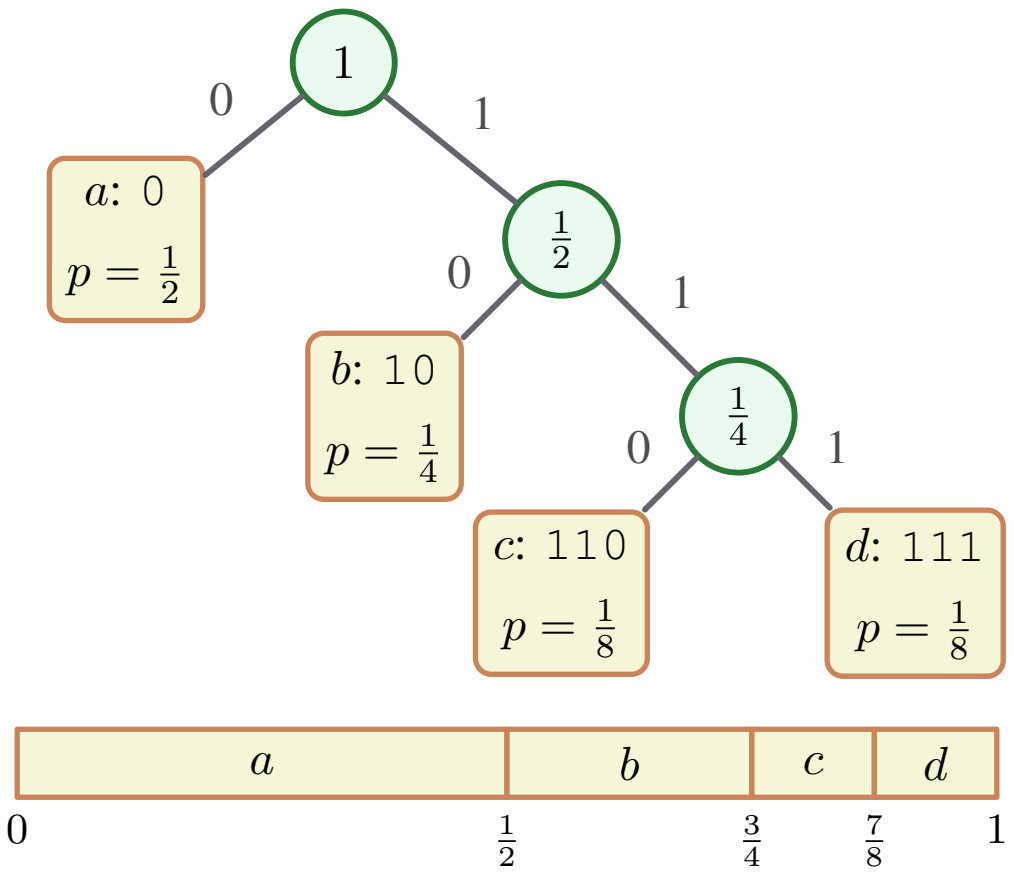

\emph{Prefix codes.} A binary code assigns to each symbol $x$ of a finite alphabet $\mathcal{X}$ a \emph{codeword} $c(x)$, which is a binary string of length $l(x)$; sequences of symbols are encoded by concatenating codewords. In a \emph{prefix code}, no codeword is a prefix (\ie, the initial bits) of another one, so that a receiver can decode each symbol as soon as its codeword ends. A prefix code can be drawn as a binary tree whose leaves are the codewords (Figure~\ref{fig:code_tree}).

\begin{lem}[Kraft inequality] \label{lem:Kraft}
The positive integers $l(x)$, $x \in \mathcal{X}$, are the codeword lengths of some prefix code if, and only if, $\sum_{x} 2^{-l(x)} \leq 1$.
\end{lem}

\begin{IEEEproof}
Identify each binary string $s$ of length $k$ with the interval $[m 2^{-k}, (m+1) 2^{-k}) \subset [0,1)$, where the $k$-bit binary representation of $m \in \mathbb{N}_0$ is $s$. Two such intervals are either nested or disjoint, and they are nested if and only if one string is a prefix of the other. Hence, a code is a prefix code if and only if the intervals of its codewords are disjoint, so that their total length, $\sum_x 2^{-l(x)}$, is at most one, which proves necessity. Conversely, arrange the prescribed codeword lengths in nondecreasing order and allocate the corresponding intervals consecutively, starting at zero. 
By the assumed inequality, all intervals fit within $[0,1)$. Moreover, the intervals placed before one of length $2^{-k}$ are at least as long, and have lengths that are powers of $\tfrac12$, so each interval of length $2^{-k}$ begins at an integer multiple $m < 2^k$ of its length. It is therefore the interval of the codeword given by the $k$-bit binary representation of $m$, and since the intervals are disjoint, these codewords form a prefix code.
%Each interval begins at an integer multiple of its length, and Kraft's inequality ensures that all intervals fit within $[0,1)$.
%Identify each codeword $s$ of length $k$ with the interval of numbers in $[0,1)$ whose binary expansion begins with $s$, of length $2^{-k}$; then, a code is a prefix code if, and only if, these intervals are disjoint.
\end{IEEEproof}

\emph{Entropy and divergence.} The \emph{entropy} of a random variable $X$ with pmf $p$ is $H(X) = H(p) := -\E\{\log p(X)\}$. The \emph{Kullback--Leibler divergence} between two pmfs $p$ and $q$ on $\mathcal{X}$ is $\KL(p \| q) := \E_{X \sim p}\{\log [p(X)/q(X)]\}$.

\begin{lem}[Gibbs' inequality] \label{lem:Gibbs}
$\KL(p \| q) \geq 0$, with equality if and only if $p = q$.
\end{lem}

\begin{IEEEproof}
If $q(x)=0$ for some $x$ with $p(x)>0$, then $\KL(p\|q) = +\infty$. Otherwise, since $\ln t \leq t - 1$, with equality only at $t = 1$, $-\KL(p\|q) \ln 2 = \sum p(x) \ln [q(x) / p(x)] \leq \sum [q(x) - p(x)] \leq 0$ (where the sums are over all $x$ with $p(x) > 0$), with equality in both steps if and only if $q(x) = p(x)$ for all $x$.
\end{IEEEproof}

\begin{thm}[Source coding theorem] \label{thm:source_coding}
Let $X \sim p$. Every prefix code satisfies $\E\{l(X)\} \geq H(X)$, with equality if and only if $l(x) = -\log p(x)$ for all $x$. Conversely, there is a prefix code with $l(x) = \lceil -\log p(x) \rceil$, so that $\E\{l(X)\} < H(X) + 1$; by coding blocks of $k$ independent symbols together, the average length can be made smaller than $H(X) + 1/k$ bits per symbol.
\end{thm}

\begin{IEEEproof}
For the first part, let $K := \sum_x 2^{-l(x)}$ (which satisfies $K \leq 1$ by Lemma~\ref{lem:Kraft}), and $r(x) := 2^{-l(x)}/K$ a pmf. Then $\E\{l(X)\} - H(X) =  \sum_x p(x) \log [p(x)/2^{-l(x)}] = \KL(p\|r) - \log K \geq 0$ by Lemma~\ref{lem:Gibbs}, with equality if and only if $p = r$ and $K = 1$, \ie, $l(x) = -\log p(x)$. The second part follows from Lemma~\ref{lem:Kraft}, since $\sum_x 2^{-\lceil -\log p(x) \rceil} \leq \sum_x p(x) = 1$. Applying the same argument to blocks of $k$ independent symbols, whose entropy is $kH(X)$, and dividing by $k$ gives the final assertion.
\end{IEEEproof}

By Theorem~\ref{thm:source_coding}, we say that a \emph{code for $p$} spends $-\log p(x)$ bits on $x$; practical methods such as arithmetic coding come arbitrarily close to this ideal~\cite{MacKay-03}. A code designed for the wrong pmf leads to an inefficient compression, as measured by the Kullback--Leibler divergence:

\begin{cor}[Mismatched codes] \label{cor:mismatch}
If $X\sim p$ is encoded using the ideal code lengths for $q$, the average length is $-\mathbb E_{X\sim p}\{\log q(X)\}=H(p)+\KL(p \| q) \geq H(p)$.
%If $X \sim p$ is encoded with a code for $q$, the average length is $-\E_{X \sim p}\{\log q(X)\} = H(p) + \KL(p \| q) \geq H(p)$.
\end{cor}

\emph{Conditional coding.} If both Alice and Bob know the value $y$ of a random variable $Y$, Alice can encode $X$ with a code for the conditional pmf $p(\cdot\,|y)$. Averaging over both $X$ and $Y$, the ideal code length is the \emph{conditional entropy} $H(X|Y) := -\E\{\log p(X|Y)\}$. Since $p(x,y) = p(y)\,p(x|y)$,
\begin{equation} \label{eq:chain_rule}
-\log p(x, y) = -\log p(y) - \log p(x | y),
\end{equation}
\ie, sending $y$ with a code for $p(y)$, followed by $x$ with a code for $p(\cdot\,|y)$, takes exactly as many bits as sending the pair with a code for $p(x,y)$. Taking expectations gives the \emph{chain rule} $H(X,Y) = H(Y) + H(X|Y)$.

\emph{Behavior of compressed bits.} Intuitively, an optimal compressor should produce independent fair bits (\ie, equal to $0$ or $1$ with probability $1/2$), since any remaining statistical redundancy could potentially be exploited for further compression. The following lemma makes this intuition precise for dyadic pmfs.

\begin{lem} \label{lem:fair_bits}
Let $p$ be a dyadic pmf, and let $c$ be a prefix code with $l(x) = -\log p(x)$ for all $x$.
\begin{enumerate}
\item[(a)] If independent fair bits are fed to the decoder of $c$, the decoder outputs $x$ with probability $p(x)$, after consuming $-\log p(x)$ bits.
%If $X\sim p$, then, conditional on reaching any internal node of the code tree, the two outgoing branches are equiprobable. Consequently, the encoding $c(X_1)c(X_2)\cdots$ of an infinite i.i.d. sequence $X_1,X_2,\ldots\sim p$ consists of independent fair bits (\ie, equal to $0$ or $1$ with probability $\tfrac12$).
%If $X \sim p$, then each bit of $c(X)$ equals $0$ or $1$ with probability $\tfrac12$, independently of the previous bits; the same holds for the encoding $c(X_1) c(X_2) \cdots$ of an i.i.d.\ sequence $X_1, X_2, \ldots$.
\item[(b)] Conversely, the encoding $c(X_1)c(X_2)\cdots$ of an infinite i.i.d. sequence $X_1,X_2,\ldots\sim p$ consists of independent fair bits.
%If independent fair bits are fed to the decoder of $c$, the decoder outputs $x$ with probability $p(x)$, after consuming $-\log p(x)$ bits.
\end{enumerate}
\end{lem}

\begin{IEEEproof}
(a) The decoder outputs $x$ if and only if the first $l(x)$ bits coincide with $c(x)$, which occurs with probability $2^{-l(x)}=p(x)$. Conditional on any decoded symbol, the remaining bits are again independent fair bits. Thus, repeated decoding produces an i.i.d. sequence with pmf $p$. (b) Encoding this sequence recovers the original sequence of independent fair bits, proving the claim.
%For (a), since $\sum_x 2^{-l(x)} = \sum_x p(x) = 1$, the code is \emph{complete}, \ie, every internal node has two children.
%The probability of reaching a node at depth $k$ is the sum of $2^{-l(x)}$ over all leaves below it, which equals $2^{-k}$ by induction from the leaves upwards (see Figure~\ref{fig:code_tree}). Hence, conditional on reaching any internal node, each of its children is reached with probability $2^{-(k+1)}/2^{-k}=1/2$.  Since successive symbols are independent, this also holds across codeword boundaries. Finally, because the code is a prefix code, the preceding bits determine which codewords have been completed and which node of the tree has been reached. Thus, each bit is fair and independent of all preceding bits.
%Hence, the probability that $c(X)$ passes through a node at depth $k$, \ie, the sum of $2^{-l(x)}$ over the leaves below that node, is $2^{-k}$, as in Figure~\ref{fig:code_tree}, so each branch is taken with probability $\tfrac12$.
%For (b), the decoder outputs $x$ if and only if the first $l(x)$ bits coincide with $c(x)$, which occurs with probability $2^{-l(x)} = p(x)$. In that case, it consumes exactly $l(x)=-\log p(x)$ bits.
\end{IEEEproof}

Part (a) says that decoding fair coin flips with a code for $q$ is a way of sampling from $q$ that uses up $-\log q(z)$ bits for the sample $z$; since encoding inverts decoding, anybody who knows $q$ and $z$ can recover those bits by encoding $z$. This is the essence of bits-back coding.

\emph{Continuous variables.} A variable $X$ with a continuous density $p$ must be quantized before being described, say, on a grid of cells of volume $\delta$. The cell containing $x$ then has probability $\approx p(x)\,\delta$, and costs $\approx -\log p(x) - \log \delta$ bits. 
The term $-\log\delta$ grows as $\delta \to 0$, but it is independent of the density and therefore cancels in differences of code lengths, leaving quantities such as $\log[p(x)/q(x)]$, provided both densities are positive and finite at $x$.
%The term $-\log \delta$ grows without bound as $\delta \to 0$, but it does not depend on the density, so \emph{differences} of code lengths, such as $\log[p(x)/q(x)]$, remain finite.
Consequently, Corollary~\ref{cor:mismatch} and the chain rule \eqref{eq:chain_rule} carry over to densities, with sums replaced by integrals and entropies by \emph{differential} entropies $h(X) := -\E\{\log p(X)\}$. The same holds for bits-back coding: if a continuous latent variable $z$ is quantized with cells of volume $\delta$, Alice spends $\approx -\log p(z) - \log\delta$ bits to send it, and Bob gives back $\approx -\log q(z) - \log\delta$ bits, so the net cost approaches $\log[q(z)/p(z)]$ as $\delta \to 0$~\cite{Hinton-vanCamp-93}, \cite[Sec.~28.3]{MacKay-03}.
\end{document}